\documentclass[10pt,twocolumn,letterpaper]{article}

\usepackage[pagenumbers]{cvpr}      

\usepackage{enumitem}

\usepackage[nointegrals]{wasysym}
\usepackage{colortbl}
\usepackage{tabularx}
\usepackage{tikz}

\usepackage[T1,OT1]{fontenc}
\usepackage[pass]{geometry}
\usepackage{tcolorbox}
\newtcolorbox{supprompt}{colback=black!5,colframe=black!20,boxrule=0.3pt,
  arc=0pt,left=4pt,right=4pt,top=4pt,bottom=4pt,
  before skip=3pt,after skip=4pt,fontupper=\fontsize{9}{10.5}\selectfont}

\definecolor{cvprblue}{rgb}{0.21,0.49,0.74}
\usepackage[pagebackref,breaklinks,colorlinks,allcolors=cvprblue]{hyperref}

\usepackage{booktabs} 
\usepackage{xcolor}   
\usepackage{pifont}   

\def\confName{CVPR}
\def\confYear{2027}

\title{SayCan+: Equip Your Buddy Assistant with Human \\ Commonsense and Social Knowledge}

\author{%
  Zhiming~Zhang \quad
  Juntao~Liang\thanks{%
    Juntao Liang and Wei Chen contributed equally as co-second authors.%
  } \quad
  Wei~Chen\footnotemark[1] \quad
  Yuhe~Tian \quad
  Junbin~Xiao\thanks{Corresponding author: Junbin Xiao.}%
  \\[5pt]
  University of Science and Technology of China\\[2pt]
  {\fontencoding{T1}\selectfont\small
   \texttt{\{zzm200629, infinity42, wei\_chen, Tian-yuhe\}@mail.ustc.edu.cn}\quad
   \texttt{Junbinxiao@ustc.edu.cn}}
}

\makeatletter
\apptocmd{\@maketitle}{%
  \par\begingroup
  \centering
  \includegraphics[width=1.0\textwidth,trim=0 20bp 0 30bp,clip]
    {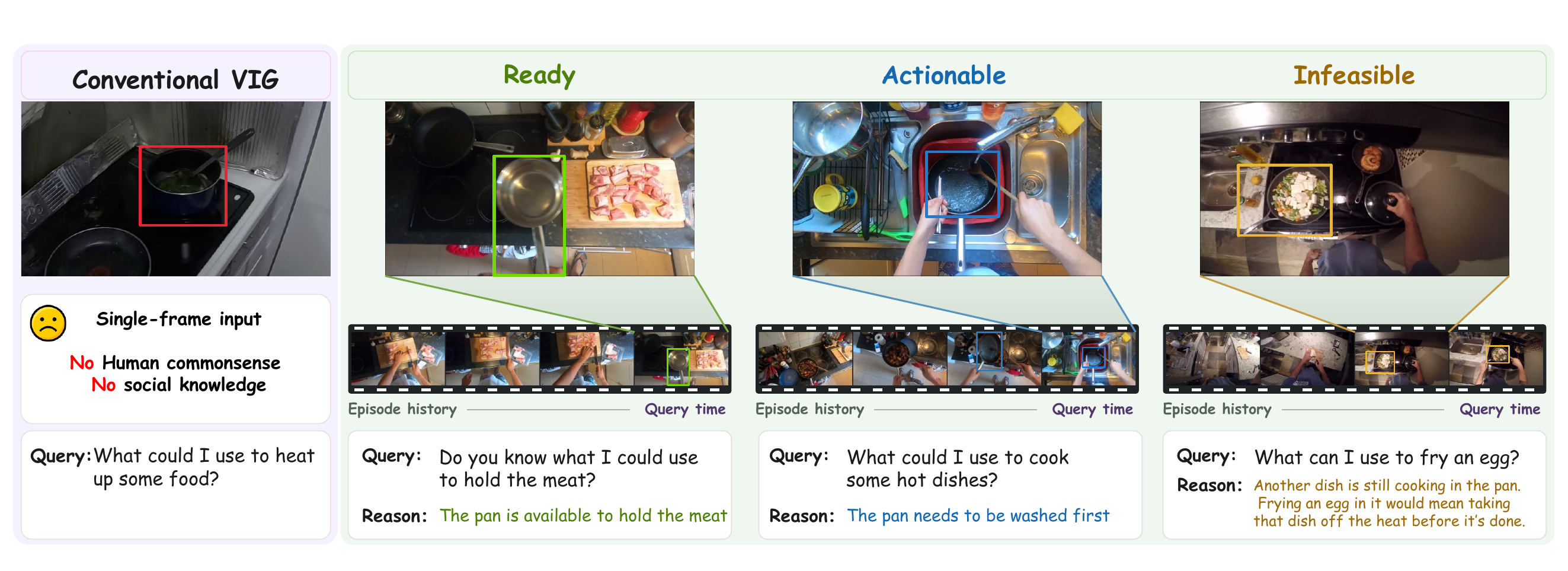}\par
  \setlength{\abovecaptionskip}{3pt}
  \def\@captype{figure}
  \captionsetup{hypcap=false} 
  \caption{%
    Examples from \textbf{IntentVideo}.
    Grounding human intentions requires understanding not only
    what an object can do, but also whether it is available:
    \textbf{READY} objects can be used immediately,
    \textbf{ACTIONABLE} objects require preparation, and
    \textbf{INFEASIBLE} objects cannot fulfill the intention
    under the current constraints.
    Filmstrips show the observation history for each example.
  }
  \label{fig:intentvideo_teaser}
  \vspace{12pt} 
  \endgroup
}{}{\PackageError{intentvideo-teaser}
  {Could not attach the teaser to the title}{}}
\makeatother

\AtBeginEnvironment{abstract}{\setlength{\parskip}{0pt}}

\makeatletter
\newenvironment{compactheadings}{%
  \renewcommand{\cvprsubsection}{%
    \@startsection{subsection}{2}{\z@}{-2pt}{2pt}{\elvbf}}%
  \renewcommand{\paragraph}{%
    \@startsection{paragraph}{4}{\z@}{0pt}{-1em}{\normalfont\normalsize\bfseries}}%
}{\par}
\makeatother

\begin{document}
\maketitle
\begin{abstract}
Multimodal large language models hold the promise of becoming everyday companions that help people act in the physical world.
Fulfilling this promise requires human commonsense and social knowledge: an object that fits a need may still require preparation, be occupied by someone else, or no longer be available.
Such judgments depend on both the present scene and what happened before.
We introduce \mbox{\textbf{IntentVideo}}, a human-annotated benchmark for state-aware visual intention grounding, comprising 3,916 queries across 832 egocentric video tasks.
Models must interpret implicit intentions, assess whether objects are readily available, require preparation, or are unavailable, and localize them using temporally valid visual evidence.
We further propose \mbox{\textbf{SayCan+}}, a unified framework combining state-contrastive data augmentation and {ReFiD-GRPO} to improve availability reasoning and temporal evidence selection.
On the test split, \mbox{SayCan+} achieves 35.61\% macro mIoU, 
compared with 25.65\% for zero-shot GPT-6-Sol~\cite{openai2026gpt6sol}.
Together, IntentVideo and \mbox{SayCan+} provide a foundation for assistants that connect human needs with appropriate choices in everyday environments.
\end{abstract}    
\section{Introduction}
\label{sec:introduction}

Embodied AI brings language and visual perception into the physical world,
opening a path toward assistants that help people carry out everyday
activities~\cite{driess2023palmeembodiedmultimodallanguage,ahn2022icanisay}.
For wearable assistants, this requires understanding needs from the user's
perspective and connecting them to appropriate objects in the surrounding
environment~\cite{xiao2025egoblindegocentricvisualassistance}. Egocentric video provides both the current view and a record
of recent experience~\cite{grauman2022ego4dworld3000hours}. Turning this experience into
useful assistance requires deciding what the user can actually use.

Visual intention grounding (VIG) connects implicit goals to concrete objects.
IntentionVG~\cite{wang-etal-2024-beyond-literal} and EgoIntention~\cite{sun2026visualintentiongroundingegocentric} study functional object selection in
images, while ToG-Bench~\cite{xu2026togbenchtaskorientedspatiotemporalgrounding}
extends task-oriented grounding to egocentric videos.
These advances establish an important connection between human needs and
visual localization. Everyday assistance further requires judging whether
a functionally relevant instance is available under the conditions that
hold when the need arises.

This judgment brings \emph{human commonsense and social knowledge} into
grounding. For a request to fry an egg, a pan may be usable immediately,
require washing, or already be occupied by someone else's cooking.
All three instances have the relevant function, yet they support different
choices. Physical condition determines the preparation required; social
context determines whether using an object would interrupt another
person's activity. Availability therefore depends on the relation between
an intention, an object, and its current circumstances
(Fig.~\ref{fig:intentvideo_teaser}).

These circumstances also change over time. A useful object may have left
the field of view before the request, making earlier observations necessary.
Yet retrieving its appearance is insufficient: a previously empty pan may
have since been put to use. Tracking preserves instance identity across
observations~\cite{tang2023egotrackslongtermegocentricvisual}, but assistance additionally requires
evidence that supports the object's current state. The challenge is thus to
connect \emph{availability reasoning} with \emph{temporally valid grounding}.

We introduce \mbox{\textbf{IntentVideo}}, a benchmark that evaluates these
capabilities together in egocentric video. Given an implicit intention and
observations available at query time, models ground functionally relevant
objects according to three availability states: \emph{Ready},
\emph{Actionable}, and \emph{Infeasible}.
The benchmark contains 3,916 human-written queries across 832 video tasks.
Humans establish the intentions, state judgments, spatial annotations, and
valid evidence intervals, with tracking assisting box propagation.
This formulation makes physical and social constraints part of the
grounding criterion and evaluates whether historical evidence remains
applicable to the current request.

We further propose \mbox{\textbf{SayCan+}}, a unified framework that learns
both what makes an instance appropriate and where its supporting evidence
can be found. State-contrastive insertion augmentation uses image editing
to provide verified availability contrasts within a shared intention and scene, strengthening
state-aware instance selection. Repair-guided Frame-ID GRPO
(ReFiD-GRPO) turns unsuccessful evidence selections into verified
correction targets, improving temporal selection. The two components
support a single evidence-to-object inference procedure without test-time
editing or repair.

On the test split, SayCan+ achieves 35.61\% macro mIoU, improving a matched
supervised baseline by 3.95 percentage points. Zero-shot GPT-6-Sol reaches
25.65\%, illustrating the challenge for current MLLMs. Controlled
experiments examine the contribution of each component and the remaining
gap between retrieving valid evidence and grounding it accurately.

Our contributions are threefold:
\begin{enumerate}[label=\arabic*.]
  \item We introduce \textbf{IntentVideo}, a human-annotated benchmark
  connecting implicit intentions, physical and social availability, and
  temporally valid object grounding.
  \item We develop \textbf{SayCan+}, a unified framework combining
  state-contrastive insertion augmentation and ReFiD-GRPO to learn
  availability distinctions and evidence selection.
  \item We benchmark current models and provide controlled analyses
  of both components, identifying the transfer from temporal
  selection to spatial grounding as a remaining challenge.
\end{enumerate}

\section{Related Work}
\label{sec:related_work}

\begin{figure*}[!t]
  \centering
  \includegraphics[width=\textwidth]{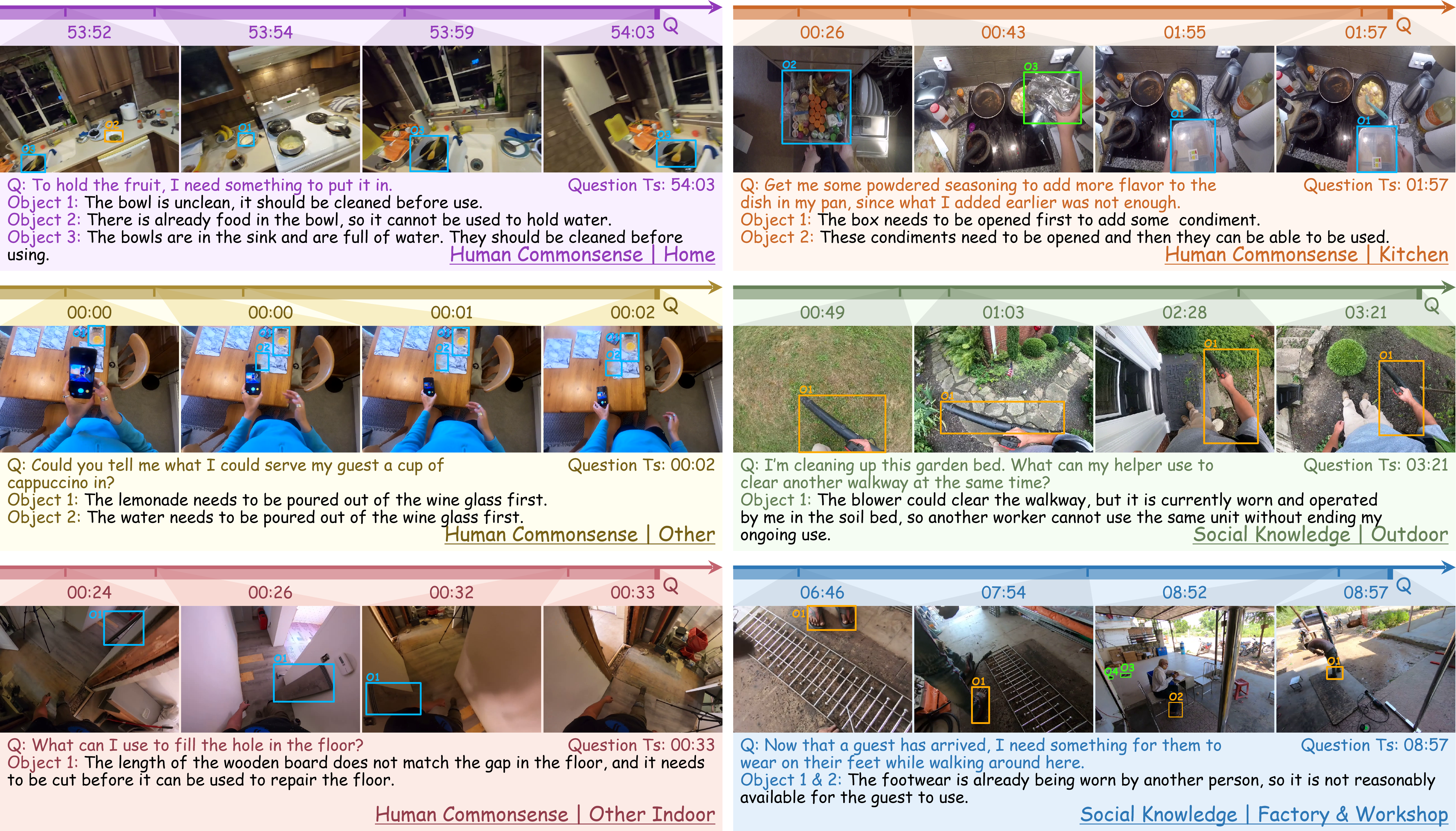}
  \caption{Examples from six IntentVideo scenes: Home, Kitchen, Other,
  Outdoor, Other Indoor, and Factory \& Workshop, from left to right and
  top to bottom. Frames, queries, and reasons illustrate object availability.}
  \label{fig:scene_examples}
\end{figure*}

\subsection{Video Grounding and Episodic Evidence}
\label{sec:related_datasets}
VidSTG~\cite{zhang2020doesexistspatiotemporalvideo} and RefEgo~\cite{kurita2023refegoreferringexpressioncomprehension} extend
localization to video. Ego4D's episodic-memory tasks
retrieve evidence from past observations~\cite{grauman2022ego4dworld3000hours}, while
EgoTracks~\cite{tang2023egotrackslongtermegocentricvisual} evaluates persistent object tracking.
More directly related, ToG-Bench~\cite{xu2026togbenchtaskorientedspatiotemporalgrounding} studies task-oriented
spatio-temporal grounding in egocentric video. These tasks establish the
importance of temporal context. IntentVideo additionally ties admissible
object evidence to its availability at query time, distinguishing the
continued identity of an object from the continued validity of an observation.

\subsection{Augmentation for Grounded Learning}
\label{sec:related_augmentation}
Copy-Paste~\cite{ghiasi2021simplecopypastestrongdata} uses segmented object insertion to
expand visual training examples. For availability-aware grounding,
inserted instances must also support the intended state distinction.
Our augmentation therefore constructs task-verified availability contrasts
within a shared scene and query. It extends insertion-based supervision
from the presence of an object to its suitability under the requested
physical and social conditions.

\subsection{Learning from Outcomes and Corrections}
\label{sec:related_models}
GRPO~\cite{shao2024deepseekmathpushinglimitsmathematical} learns from group-relative rewards.
Reg-GRPO~\cite{park2026deepvideor1videoreinforcementfinetuning} uses advantage regression in video
reasoning; S-GRPO~\cite{yan2026sgrpounifiedposttraininglarge} injects ground-truth trajectories
when a sampled group fails; and MURPHY~\cite{ekbote2026murphyfeedbackawaregrporetrospective} propagates
credit through feedback-conditioned refinement trees. These methods offer
different ways to use sparse outcomes and failed attempts. ReFiD-GRPO
develops this direction for evidence selection: verified corrections become
auxiliary targets under the original observation context, while the GRPO
reward group is preserved. Section~\ref{sec:refid_grpo} specifies the
correction mechanism.

\raggedbottom
\begin{compactheadings}
\providecommand{\ready}{\textsc{Ready}}
\providecommand{\actionable}{\textsc{Actionable}}
\providecommand{\infeasible}{\textsc{Infeasible}}

\section{IntentVideo Benchmark}
\label{sec:benchmark}

IntentVideo evaluates availability through query-conditioned states and
temporally valid object annotations. We define these targets
(Sec.~\ref{sec:benchmark_task}), describe their annotation
(Sec.~\ref{sec:benchmark_curation}), and analyze the resulting demands
(Sec.~\ref{sec:benchmark_statistics}).
Table~\ref{tab:intentvideo_comparison} compares related benchmarks.

\subsection{Task Formulation}
\label{sec:benchmark_task}

\noindent\textbf{Availability under an intention.}
Let $q$ denote an implicit intention expressed at time $t$.
For a functionally relevant object $o$, its availability $s(o,q,t)$
depends on the intention, physical condition, and social context.
\ready{} permits immediate use; \actionable{} requires reasonable
preparation; and \infeasible{} cannot satisfy the intention under
the current constraints, including occupation that prevents the requested
use. Functionally unrelated objects are outside these categories;
availability is assessed for each instance in context.

\noindent\textbf{Evidence that remains valid.}
We define an object's \emph{latest continuous state episode} as the interval
ending at query time $t$ during which its annotated availability remains
unchanged, starting at the state onset or first valid appearance.
Only annotated observations within this episode constitute valid evidence.
Leaving the field of view does not itself change availability, so the last
valid visible observation may precede $t$. Earlier episodes of the same
state are excluded. In supplementary Fig.~S5, the wearer wants to boil eggs after
cracking one into a bowl. The last view of the cracked egg supports
an \infeasible{} prediction even after the wearer looks away.
The earlier view of that egg intact predates the change, while
the eggs still in the carton qualify as \ready{}.

\noindent\textbf{Prediction and evaluation.}
Using only observations up to $t$, models select an evidence frame and
localize a qualifying object. We support two settings.
\emph{Separate} requests one state $c\in\{\ready{},\actionable{},\infeasible{}\}$:
\begin{equation}
    (\hat f,\hat b)=F(V_{\leq t},q,c).
    \label{eq:task}
\end{equation}
\emph{Joint} requests predictions for all three states in one response.
Neither setting provides ground-truth object names.
Each query--state pair defines a slot. A positive slot contains at least one
annotated target, potentially with multiple acceptable instances and frames.
Positivity is defined before input sampling. Predictions are matched against
the acceptable boxes in the selected frame.
Main experiments evaluate positive slots under Separate; input sampling and
metrics are specified in Sec.~\ref{sec:exp_setup}.
\begin{table*}[!t]
  \centering
  \caption{Grounding and episodic memory benchmarks. IntentVideo labels
  query-time availability and grounds objects in their latest state episode.
  I/S/V denote image, static 3D scene, and video. NR denotes unreported hours,
  $\sim$ marks estimates, and
  \protect\textcolor{black!50}{\protect\LEFTcircle}\ indicates partial coverage.
  $^{\dagger}$Intention--object pairs. $^{\ddagger}$Image--instruction--mask samples.}
  \label{tab:intentvideo_comparison}

  \begingroup
  \definecolor{ivgreen}{RGB}{0,148,88}
  \definecolor{ivred}{RGB}{210,48,48}
  \definecolor{ivimageband}{RGB}{245,239,245}
  \definecolor{ivvideoband}{RGB}{234,245,249}
  \definecolor{ivmemoryband}{RGB}{238,248,241}
  \definecolor{ivoursband}{RGB}{255,246,238}
  \newcommand{\ivyes}{\textcolor{ivgreen}{\ding{51}}}
  \newcommand{\ivno}{\textcolor{ivred}{\ding{55}}}
  \newcommand{\ivpartial}{\textcolor{black!50}{\LEFTcircle}}
  \newcommand{\ivhead}[1]{%
    \multicolumn{1}{c}{\begin{tabular}[c]{@{}c@{}}#1\end{tabular}}}

  \small
  \setlength{\tabcolsep}{5pt}
  \renewcommand{\arraystretch}{0.95}
  \setlength{\aboverulesep}{0.3ex}
  \setlength{\belowrulesep}{0.3ex}
  \begin{tabularx}{\textwidth}{>{\raggedright\arraybackslash}Xrrcccccc}
    \toprule
    \ivhead{\textbf{Benchmark}} &
    \ivhead{\textbf{Video}\\\textbf{hours}} &
    \ivhead{\textbf{\#Queries}} &
    \ivhead{\textbf{Input}} & \ivhead{\textbf{Ego.}} &
    \ivhead{\textbf{Need-driven}\\\textbf{Query}} &
    \ivhead{\textbf{Episodic}\\\textbf{Retrieval}} &
    \ivhead{\textbf{Availability}\\\textbf{Labels}} &
    \ivhead{\textbf{State-valid}\\\textbf{Evidence}} \\
    \midrule
    \rowcolor{ivimageband}
    \multicolumn{9}{l}{\textit{Image and 3D Grounding Benchmarks}} \\
    RIO~\cite{NEURIPS2023_8644353f}
      & \textemdash & 130,585$^{\dagger}$ & I
      & \ivno & \ivyes & \ivno & \ivno & \ivno \\
    ReasonSeg~\cite{Lai_2024_CVPR}
      & \textemdash & 1,218$^{\ddagger}$ & I
      & \ivno & \ivpartial & \ivno & \ivno & \ivno \\
    Intent3D~\cite{ICLR2025_e6d37cc5}
      & \textemdash & 44,990 & S
      & \ivno & \ivyes & \ivno & \ivno & \ivno \\
    EgoIntention~\cite{sun2026visualintentiongroundingegocentric}
      & \textemdash & 52,768 & I
      & \ivyes & \ivyes & \ivno & \ivno & \ivno \\
    \midrule
    \rowcolor{ivvideoband}
    \multicolumn{9}{l}{\textit{Video Grounding Benchmarks}} \\
    VidSTG~\cite{zhang2020doesexistspatiotemporalvideo}
      & $\sim$53.9 & 99,943 & V
      & \ivno & \ivno & \ivno & \ivno & \ivno \\
    ToG-Bench~\cite{xu2026togbenchtaskorientedspatiotemporalgrounding}
      & $\sim$2.4 & 2,704 & V
      & \ivyes & \ivyes & \ivno & \ivno & \ivno \\
    LongEgoRefer~\cite{kato2026longegorefer}
      & $\sim$326.5 & 1,498 & V
      & \ivyes & \ivno & \ivno & \ivno & \ivno \\
    \midrule
    \rowcolor{ivmemoryband}
    \multicolumn{9}{l}{\textit{Egocentric Episodic Memory Benchmarks}} \\
    Ego4D-NLQ~\cite{grauman2022ego4dworld3000hours}
      & 227 & 19.2k & V
      & \ivyes & \ivno & \ivyes & \ivno & \ivno \\
    Ego4D-VQ2D~\cite{grauman2022ego4dworld3000hours}
      & 433 & 22,602 & V
      & \ivyes & \ivno & \ivyes & \ivno & \ivno \\
    EGOSTREAM~\cite{forte2026egostream}
      & NR & 2,250 & V
      & \ivyes & \ivno & \ivyes & \ivno & \ivpartial \\
    \midrule
    \rowcolor{ivoursband}
    \textbf{IntentVideo (Ours)}
      & 99.65 & 3,916 & V
      & \ivyes & \ivyes & \ivyes & \ivyes & \ivyes \\
    \bottomrule
  \end{tabularx}
  \endgroup
\end{table*}

\subsection{Data Curation}
\label{sec:benchmark_curation}

\noindent\textbf{Videos and human intentions.}
We collect egocentric videos from Ego4D~\cite{grauman2022ego4dworld3000hours},
EPIC-KITCHENS~\cite{damen2020epic}, and HD-EPIC~\cite{Perrett_2025_CVPR},
covering Kitchen, Factory \& Workshop, Home, Outdoor, Other Indoor, and
Other (Fig.~\ref{fig:scene_examples}). Human annotators select query times
and write function-driven requests grounded in the ongoing activity.
They identify relevant objects observed before each query, assign
query-conditioned availability labels, and annotate seed boxes, with
explanations of the preparation or constraint underlying availability.
Reviewers check query naturalness, functional relevance, state judgments,
and localization. Human judgment establishes the semantic targets;
tracking assists box propagation.

\noindent\textbf{State-valid tracks and verification.}
SAM~3.1~\cite{ICLR2026_e0982cbc} propagates seed boxes into candidate tracks.
Annotators correct missing or drifting boxes, mark the latest state onset,
and exclude earlier episodes. This temporal check is essential: an accurate
identity track can still contain evidence of an outdated state.
Final review checks identity, episode boundaries, and label--rationale
consistency. Each query is thus associated with acceptable instances and
their state-valid evidence, rather than a single favored answer.

\begin{figure*}[t]
  \centering
  \includegraphics[width=0.92\textwidth,trim=0 8pt 0 0,clip]{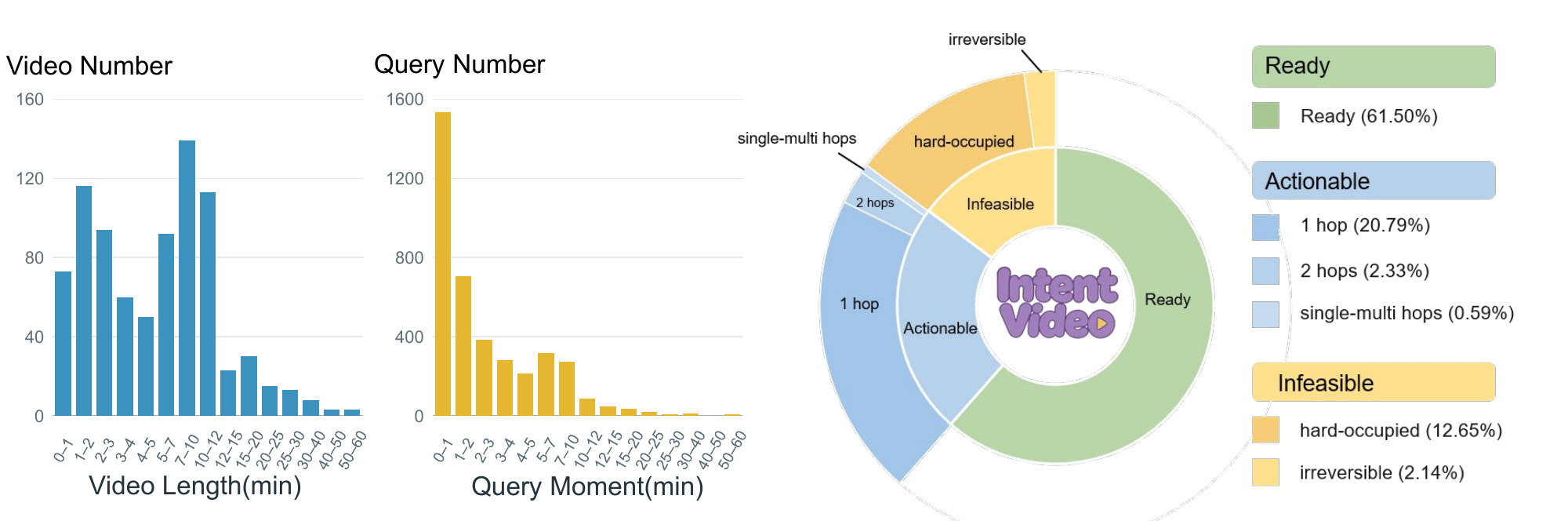}
  \setlength{\abovecaptionskip}{3pt}
  \caption{Video lengths, query times, and availability states of the
  annotated object--state groups, from left to right.}
  \label{fig:dataset_overview}
\end{figure*}
\begin{figure}[t]
  \centering
  \includegraphics[width=\columnwidth,trim=0 8pt 0 0,clip]{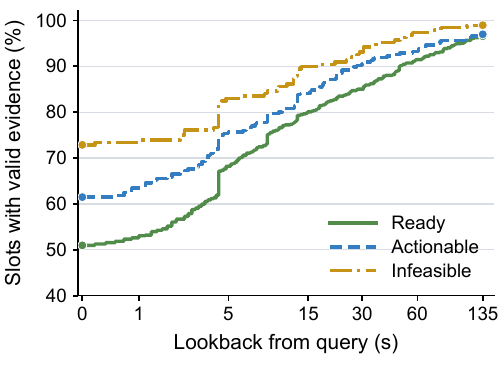}
  \setlength{\abovecaptionskip}{2pt}
  \caption{\textbf{Historical evidence coverage on test.} Coverage within
  lookback $W$ using the fixed 135-s Uniform-32 input. All positive slots
  remain in each state's denominator. Time uses a $\log(1+W)$ scale.}
  \label{fig:query_evidence}
\end{figure}
\subsection{Statistics and Analysis}
\label{sec:benchmark_statistics}

\noindent\textbf{Benchmark composition.}
IntentVideo contains 3,916 queries across 832 videos, with 5,281
query-conditioned object--state groups. Each group associates an object
with its state for a query, not a globally unique physical object.
We partition videos into train/validation/test sets of
416/208/208 videos and 1,958/918/1,040 queries, respectively.
Kitchen and Factory \& Workshop account for 82.0\% of videos.
Video duration and query timing vary across activities
(Fig.~\ref{fig:dataset_overview}); the experimental input budget is fixed
separately in Sec.~\ref{sec:exp_setup}.

\noindent\textbf{Function does not imply immediate use.}
The state distribution makes availability a substantive part of grounding:
61.50\% of object--state groups are \ready{}, 23.71\% are \actionable{},
and 14.79\% are \infeasible{} (Fig.~\ref{fig:dataset_overview}, right).
Thus, 38.50\% of functionally relevant groups cannot be used immediately.
Preparation ranges from a single action to several steps.
Of the 781 \infeasible{} groups, 668 (85.5\%) are hard-occupied.
A chair covered with bedding can be cleared for use. Taking a
colleague's chair while they are sitting in it would require them
to give up their seat.

\noindent\textbf{Historical evidence coverage.}
Figure~\ref{fig:query_evidence} uses the same 1,151 positive test slots
and fixed Uniform-32 inputs as Sec.~\ref{sec:exp_setup}.
For each lookback $W$, coverage is the fraction of slots with at least
one valid supplied frame in $[t-W,t]$, without resampling.
Across states, coverage rises from 57.25\% at the query frame to
97.05\% over the full 135-s window. History makes 458 additional slots
reachable; the remaining 34 stay in the denominator.
This measures evidence availability under the experimental input budget,
independently of a model's ability to retrieve and localize it.

\section{Method}
\label{sec:method}

\subsection{Overview}
\label{sec:method_overview}

\mbox{SayCan+} couples availability-aware spatial grounding with temporal
evidence selection (Fig.~\ref{fig:saycan_pipeline}). State contrasts teach
the spatial component which instance satisfies the requested availability;
verified corrections teach the temporal component where to find evidence.
Section~\ref{sec:saycan_framework} develops these learning mechanisms, and
Sec.~\ref{sec:training_inference} describes their staged training and
integration into a single frame-and-box prediction procedure.

\begin{figure*}[t]
  \centering
  \includegraphics[width=0.74\textwidth]{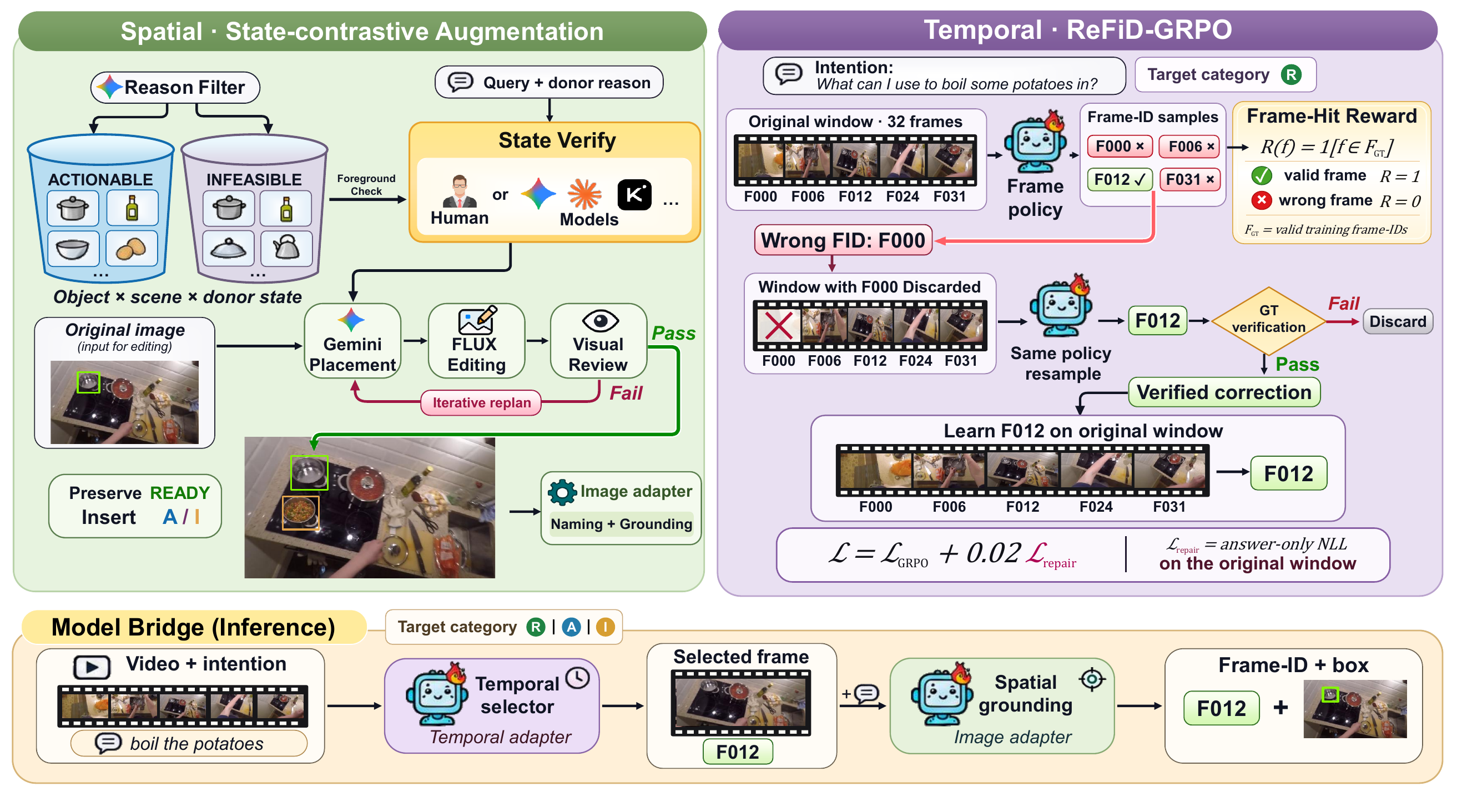}
  \caption{\textbf{SayCan+.} State-contrastive insertion teaches availability; ReFiD-GRPO teaches evidence selection. The two adapters connect at inference without editing or repair.}
  \label{fig:saycan_pipeline}
\end{figure*}

\subsection{SayCan+: Learning State and Evidence}
\label{sec:saycan_framework}

We instantiate the framework with spatial and temporal adapters of the
same MLLM backbone. Both condition on the intention $q$ and target state
$c$, following the Separate formulation in
Sec.~\ref{sec:benchmark_task}. The spatial adapter learns from
original and augmented images; the temporal adapter learns from real
video windows. Their training signals address complementary grounding decisions.

\subsubsection{State-Contrastive Insertion Augmentation}
\label{sec:augmentation}

We construct training examples in which availability distinguishes
functionally relevant instances within the same scene and intention.
An additional \actionable{} or \infeasible{} object is inserted into
a real training image while preserving its original \ready{} target.
Candidates are matched by object category and scene, then verified
against the intended query and state. Image editing preserves the
original target and the inserted object's state cues; subsequent
visual review accepts the result or triggers repair or rejection.
Our main configuration uses human judgment for the task-conditioned
verification step, with model-based alternatives examined in
Sec.~\ref{sec:verifier_variants}.

Each accepted image $\widetilde I$ supplies two targets for the same
query $q$:
\begin{equation}
 \widetilde{\mathcal D}_{I}(\widetilde I,q)=
 \{(c_r,n_r,b_r),\;(c_d,n_d,b_d)\},
\label{eq:paired_states}
\end{equation}
where $n$ and $b$ denote an object name and its bounding box,
$c_r$ is \ready, and $c_d$ is \actionable\ or \infeasible.
Conditioning on $c_r$ selects the preserved object, whereas
conditioning on $c_d$ selects the added instance. The pair makes
availability relevant to localization even when the object category
and surrounding scene are shared. We use these examples for
supervised naming and grounding; the contrast is provided by the
training data rather than an additional contrastive loss.
Augmentation operates on training images, while temporal learning
uses the original videos and their human-annotated state episodes.

\subsubsection{Repair-guided Frame-ID GRPO}
\label{sec:refid_grpo}

ReFiD-GRPO discovers verified alternatives to failed evidence selections
and learns them under the original observation context. The benchmark's
valid-evidence annotations (Sec.~\ref{sec:benchmark_task}) verify both
rewards and correction targets.

Let $x=(H,q,c)$ contain the sampled pre-query history $H$, intention
$q$, and target state $c$. Let $\mathcal F_x^+$ be the set of supplied
frame identifiers with valid target boxes under the benchmark's
state-episode annotations. For $G$ sampled responses, a predicted
identifier $\hat f_i$ receives reward
\begin{equation}
 r_i=\mathbf{1}[\hat f_i\in\mathcal F_x^+],\qquad
 A_i=\frac{r_i-\operatorname{mean}(r_{1:G})}
 {\operatorname{std}(r_{1:G})+\epsilon}.
\label{eq:frame_reward}
\end{equation}
This set-based reward accepts any valid evidence frame. We use the
group-relative advantages in the clipped, KL-regularized GRPO
objective~\cite{shao2024deepseekmathpushinglimitsmathematical}, denoted
$\mathcal L_{\mathrm{GRPO}}$.

When all sampled frames are invalid, relative rewards provide no
direction toward a better choice. ReFiD-GRPO supplements this signal
by using a failed selection to search for a correction. For each
well-formed but incorrect prediction, we temporarily exclude its
selected frame and sample another response from the remaining
history. Each attempt starts from the original history, and retained
frames keep their identifiers. A correction is accepted only if it
selects a remaining frame in $\mathcal F_x^+$. This procedure applies
to incorrect responses in both mixed-success and all-failed groups.

The reduced history is used to discover a correction; learning takes
place on the complete original history. Let $\mathcal C_x$ contain the
distinct verified frame identifiers recovered for $x$. We supervise
their serialized answers $a_f$ with token-averaged negative
log-likelihood:
\begin{equation}
 \mathcal L_{\mathrm{rep}}(x)=
 -\frac{1}{|\mathcal C_x|}\sum_{f\in\mathcal C_x}
 \frac{\log\pi_T(a_f\mid H,q,c)}{|a_f|}.
\label{eq:repair_nll}
\end{equation}
We set $\mathcal L_{\mathrm{rep}}(x)=0$ when no correction is recovered.
The temporal training objective is
\begin{equation}
 \mathcal L_T=\mathcal L_{\mathrm{GRPO}}
 +\eta\,\mathbb E_x[\mathcal L_{\mathrm{rep}}(x)].
\label{eq:refid_loss}
\end{equation}
The expectation includes all original training windows, with
$\eta=0.02$ controlling the auxiliary weight. Corrections provide answer-only
supervision outside the original reward group. Thus, training learns
to select recovered evidence in the presence of the original
distractors, matching the context available at inference. Training
annotations verify the answers without entering the policy input.

\subsection{Training and Inference}
\label{sec:training_inference}

We first train the spatial adapter on original and augmented images
using naming and grounding supervision, following the decomposition
of EgoIntention~\cite{sun2026visualintentiongroundingegocentric}.
The temporal adapter is initialized from this checkpoint, supervised
for frame selection on real video windows, and then refined with
ReFiD-GRPO. The spatial checkpoint remains fixed during temporal
training. This transfers state distinctions into temporal initialization
while retaining a dedicated image grounder.

At inference, the temporal adapter selects an evidence frame $\hat f$
and the spatial adapter grounds an instance in its image $I_{\hat f}$:
\begin{equation}
\begin{aligned}
 \hat f &\sim \pi_T(\cdot\mid H,q,c),\\
 \hat n &\sim \pi_S(\cdot\mid I_{\hat f},q,c),\\
 \hat b &\sim \pi_S(\cdot\mid I_{\hat f},q,c,\hat n).
\end{aligned}
\label{eq:saycan_factorization}
\end{equation}
The predicted frame and box form the output defined in
Sec.~\ref{sec:benchmark_task}. Inference uses the predicted object name
and the complete supplied history; editing and correction are confined
to training. Experimental settings and the Joint comparison are
specified in Sec.~\ref{sec:experimental_setup}.

\section{Experiments}
\label{sec:experiments}

We evaluate IntentVideo's difficulty, isolate the contributions of
augmentation and ReFiD-GRPO, and analyze how evidence selection
affects grounding.

\begin{table*}[!t]
\centering
\caption{\textbf{Baseline results on IntentVideo.} MLLMs use Separate; detectors are state-agnostic. R@$\tau$: percentage of positive slots with valid grounding at IoU $\geq\tau$; T/NT: thinking/non-thinking. Human is an independent reference. Bold: best MLLM score.}
\label{tab:baseline-comparison}
\begingroup
\small
\rmfamily
\setlength{\tabcolsep}{2.3pt}
\setlength{\arrayrulewidth}{0.4pt}
\renewcommand{\arraystretch}{0.98}
\setlength{\extrarowheight}{0pt}
\newcommand{\ivsep}{\vrule width 0.4pt}
\newcommand{\ivthinsep}{\vrule width 0.25pt}
\newcolumntype{N}{>{\centering\arraybackslash}p{\dimexpr(\textwidth-108pt-52pt-30\tabcolsep-4\arrayrulewidth-0.75pt)/12\relax}}
\newcolumntype{O}{>{\centering\arraybackslash}p{26pt}}
\newcommand{\ivmodelgroup}[1]{%
  \specialrule{0.4pt}{1.7pt}{0.35pt}%
  \multicolumn{15}{c}{\textit{#1}}\\[-0.4pt]
  \specialrule{0.4pt}{0pt}{1.7pt}%
}
\begin{tabular}{p{108pt}!{\ivsep}NNN!{\ivthinsep}N!{\ivsep}NNN!{\ivthinsep}N!{\ivsep}NNN!{\ivthinsep}N!{\ivsep}OO}
\specialrule{0.8pt}{0pt}{2pt}
\raisebox{-5pt}{\textbf{Model}}
  & \multicolumn{4}{c!{\ivsep}}{\textbf{Ready}}
  & \multicolumn{4}{c!{\ivsep}}{\textbf{Actionable}}
  & \multicolumn{4}{c!{\ivsep}}{\textbf{Infeasible}}
  & \multicolumn{2}{c}{\textbf{Overall mIoU}} \\
\cmidrule(lr){2-5}\cmidrule(lr){6-9}\cmidrule(lr){10-13}\cmidrule(lr){14-15}
  & R@.3 & R@.5 & R@.7 & mIoU
  & R@.3 & R@.5 & R@.7 & mIoU
  & R@.3 & R@.5 & R@.7 & mIoU
  & Micro & Macro \\
\specialrule{0.4pt}{1.5pt}{1.7pt}
\rowcolor[gray]{0.88}
\textbf{Human} & 71.06 & 66.42 & 54.72 & 56.38 & 52.03 & 50.34 & 45.95 & 44.07 & 52.13 & 47.87 & 41.49 & 41.65 & 50.81 & 47.37 \\
\ivmodelgroup{Closed-source Models}
GPT-6-Sol~\cite{openai2026gpt6sol} & \textbf{47.53} & \textbf{41.38} & \textbf{32.23} & \textbf{37.63} & \textbf{35.81} & \textbf{32.09} & \textbf{28.04} & \textbf{29.86} & 11.70 & 10.11 & 7.45 & 9.47 & \textbf{31.03} & \textbf{25.65} \\
GPT-5.6-Terra~\cite{openai2026gpt56terra} & 26.24 & 14.84 & 4.95 & 17.29 & 26.35 & 13.51 & 7.77 & 16.70 & 12.23 & 7.98 & 4.79 & 9.04 & 15.79 & 14.34 \\
Gemini-3.1-Pro-Preview~\cite{google2026gemini31pro} & 24.74 & 20.84 & 17.24 & 21.27 & 27.36 & 21.62 & 16.89 & 22.29 & \textbf{19.15} & \textbf{14.89} & \textbf{11.17} & \textbf{15.11} & 20.53 & 19.56 \\
GLM-5.3-Flash~\cite{zeng2026glm} & 29.99 & 21.44 & 11.99 & 20.24 & 17.91 & 13.85 & 7.77 & 12.87 & 13.30 & 11.17 & 4.26 & 9.56 & 16.60 & 14.22 \\
\ivmodelgroup{Open-source Models}
Qwen2.5-VL-7B-Instruct~\cite{bai2025qwen25vltechnicalreport} & 0.60 & 0.00 & 0.00 & 0.68 & 0.68 & 0.00 & 0.00 & 0.79 & 0.00 & 0.00 & 0.00 & 0.52 & 0.68 & 0.66 \\
Qwen3-VL-8B-Instruct~\cite{bai2025qwen3} & 8.55 & 3.00 & 0.60 & 5.46 & 9.12 & 2.03 & 0.68 & 5.67 & 3.19 & 2.13 & 0.53 & 2.47 & 5.02 & 4.53 \\
InternVL3.5-8B (NT)~\cite{wang2025internvl3} & 1.05 & 0.15 & 0.00 & 1.93 & 1.69 & 0.34 & 0.00 & 2.33 & 0.53 & 0.00 & 0.00 & 2.64 & 2.15 & 2.30 \\
Qwen3.5-9B (NT)~\cite{qwen35blog} & 5.25 & 1.95 & 0.60 & 3.74 & 6.08 & 2.03 & 0.00 & 3.85 & 2.13 & 0.53 & 0.53 & 2.13 & 3.51 & 3.24 \\
InternVL3.5-8B (T)~\cite{wang2025internvl3} & 1.35 & 0.30 & 0.00 & 2.62 & 2.70 & 0.00 & 0.00 & 2.71 & 2.13 & 0.53 & 0.00 & 3.06 & 2.72 & 2.80 \\
Qwen3-VL-8B (T)~\cite{bai2025qwen3} & 11.24 & 3.15 & 0.75 & 7.21 & 16.22 & 7.09 & 0.68 & 10.04 & 10.64 & 3.72 & 0.53 & 6.52 & 7.83 & 7.92 \\
Qwen3.5-9B (T)~\cite{qwen35blog} & 10.04 & 4.35 & 0.30 & 7.37 & 14.86 & 5.07 & 2.03 & 9.28 & 12.23 & 4.79 & 1.06 & 8.47 & 8.04 & 8.37 \\
\ivmodelgroup{Detection Models}
GroundingDINO-Base~\cite{liu2024grounding} & 3.15 & 2.55 & 2.25 & 3.22 & 12.16 & 11.82 & 10.81 & 10.83 & 18.62 & 12.77 & 8.51 & 13.64 & 6.88 & 9.23 \\
OWLv2-Base~\cite{NEURIPS2023_e6d58fc6} & 7.50 & 6.60 & 4.95 & 6.35 & 11.15 & 8.78 & 7.43 & 8.99 & 19.68 & 10.11 & 5.32 & 12.65 & 8.06 & 9.33 \\
Florence-2-Large-FT~\cite{Xiao_2024_CVPR} & 5.70 & 4.95 & 4.35 & 4.90 & 11.82 & 11.49 & 9.46 & 10.36 & 14.89 & 10.64 & 7.45 & 11.39 & 7.36 & 8.88 \\
\specialrule{0.8pt}{1.7pt}{0pt}
\end{tabular}
\endgroup
\end{table*}

\subsection{Experimental Setup}
\label{sec:experimental_setup}
\label{sec:exp_setup}

\noindent\textbf{Protocol and metrics.}
We evaluate 1,040 test queries from 208 video tasks, comprising
1,151 positive query--state slots: 667 \ready{}, 296 \actionable{},
and 188 \infeasible{}. Each input contains up to 32 uniformly
sampled frames from the 135 seconds preceding the query, including
both endpoints. Targets follow Sec.~\ref{sec:benchmark_task}.
Invalid outputs and the 34 slots without valid sampled evidence
receive zero scores and remain in the denominator.

We report state-wise mIoU, micro mIoU over all positive slots, and
macro mIoU with equal weight for each state. Macro mIoU is the
primary metric. R@$\tau$ measures the proportion of positive slots
grounded at IoU $\geq\tau$; FrameHit measures valid frame selection
independently of box quality. Scores are percentages and gains are
percentage points (pp), computed before rounding.

\noindent\textbf{Comparisons.}
Main experiments use Separate (Sec.~\ref{sec:benchmark_task});
Joint is analyzed in Sec.~\ref{sec:exp_analysis}.
Table~\ref{tab:baseline-comparison} groups closed-source MLLMs,
open-source MLLMs, and state-agnostic detectors.
Human results provide an independent reference using a separate
sample and unrestricted pre-query frames.

\noindent\textbf{Training.}
All trained configurations use Qwen3-VL-8B-Thinking~\cite{bai2025qwen3}
with LoRA~\cite{hu2021lora} and the staged procedure in
Sec.~\ref{sec:training_inference}.
The spatial adapter is jointly supervised on naming and grounding;
this differs from Joint evaluation, which requests all states together.
\emph{Base SFT} excludes augmentation and reinforcement learning.
\emph{SFT + Aug.} adds state-contrastive insertion;
\emph{SayCan+} further applies ReFiD-GRPO.
Training settings and control implementations are detailed in the
supplementary material.

\subsection{Results on IntentVideo}
\label{sec:benchmark_results}

\noindent\textbf{Availability remains challenging.}
GPT-6-Sol achieves 25.65\% macro mIoU in our zero-shot evaluation,
while the evaluated open-source MLLMs reach at most 8.37\%
(Table~\ref{tab:baseline-comparison}). Its mIoU falls from 37.63\%
on \ready{} to 9.47\% on \infeasible{}; even the best
\infeasible{} score among the evaluated MLLMs is only 15.11\%.
Grounding unavailable instances remains particularly difficult,
despite the requested state being supplied. These end-to-end
results reflect reasoning, retrieval, and localization jointly.

\noindent\textbf{SayCan+ improves state-aware grounding.}
SayCan+ reaches 35.61\% macro mIoU, exceeding the matched Base SFT
system by 3.95 pp, with the largest gain on \actionable{}
(+6.92 pp; Table~\ref{tab:system_results}).
The comparison with zero-shot GPT-6-Sol provides broader context;
component effects are examined using matched SFT and repair
controls below.

\subsection{Ablation Studies}
\label{sec:ablations}

Table~\ref{tab:system_results} summarizes the incremental
contributions of augmentation and temporal refinement.
We examine each component through controlled comparisons below.

\begin{table}[t]
\centering
\caption{\textbf{Component ablation.} R/A/I: state mIoU;
$\Delta$: macro gain over Base SFT. SayCan+ adds ReFiD-GRPO
to SFT + Aug.}
\label{tab:system_results}
\begingroup
\small
\setlength{\tabcolsep}{3pt}
\renewcommand{\arraystretch}{1.08}
\begin{tabular*}{\columnwidth}{@{\extracolsep{\fill}}lrrrrrr@{}}
\toprule
System & R & A & I & Micro & Macro & $\Delta$ \\
\midrule
Base SFT & 34.26 & 28.68 & 32.07 & 32.46 & 31.67 & --- \\
SFT + Aug. & 36.26 & 33.15 & \textbf{35.21} & 35.29 & 34.87 & +3.21 \\
\textbf{SayCan+} & \textbf{37.00} & \textbf{35.60} & 34.24 & \textbf{36.19} & \textbf{35.61} & \textbf{+3.95} \\
\bottomrule
\end{tabular*}
\endgroup
\end{table}

\subsubsection{State-Contrastive Augmentation}
\label{sec:exp_augmentation}

\noindent\textbf{Learning availability distinctions.}
Augmentation improves macro mIoU from 31.67\% to 34.87\%
(+3.21 pp). Gains are larger on \actionable{} (+4.47 pp)
and \infeasible{} (+3.14 pp) than on \ready{} (+2.01 pp),
consistent with the targeted availability contrasts.

\noindent\textbf{Grounding gains persist with fixed evidence.}
To separate these gains from changes in frame selection, we reuse
identical frame predictions while replacing only the spatial adapter
(Table~\ref{tab:augmentation_cross}). Augmentation improves macro
mIoU by 2.36 pp with Base SFT frames and 2.74 pp with augmented
SFT frames. The benefit therefore extends to grounding under the
same visual evidence.

\begin{table}[t]
\centering
\caption{\textbf{Augmentation with fixed evidence.} Macro mIoU;
each row reuses identical frame predictions.}
\label{tab:augmentation_cross}
\begingroup
\small
\setlength{\tabcolsep}{3pt}
\renewcommand{\arraystretch}{1.08}
\begin{tabular*}{\columnwidth}{@{\extracolsep{\fill}}lrrr@{}}
\toprule
Frame predictions & \multicolumn{2}{c}{Spatial training} & $\Delta$ \\
\cmidrule(lr){2-3}
 & Base & + Aug. & \\
\midrule
Base SFT & 31.67 & \textbf{34.03} & +2.36 \\
Augmented SFT & 32.13 & \textbf{34.87} & +2.74 \\
\bottomrule
\end{tabular*}
\endgroup
\end{table}

\noindent\textbf{Model-based state verification also yields gains.}
\label{sec:verifier_variants}
Using Claude Opus 5.5 or Gemini-4-Argon for task-conditioned state
verification yields 33.13\% and 32.29\% macro mIoU, exceeding
Base SFT by 1.46 and 0.62 pp, respectively.
Augmentation gains therefore extend beyond human state verification.
The retained datasets differ in content and size, so these results
compare pipeline variants rather than verifier quality.
Additional results appear in the supplementary material.

\subsubsection{ReFiD-GRPO}
\label{sec:exp_refid}

\noindent\textbf{Targeted repair improves temporal learning.}
We fix the augmented spatial adapter and compare temporal policies
from the same SFT initialization and training pool
(Table~\ref{tab:repair_controls}). ReFiD-GRPO improves macro mIoU
over standard GRPO by 1.21 pp. Relative to augmented SFT,
FrameHit increases from 69.68\% to 72.20\%, accompanied by
a 0.74 pp macro mIoU gain.

\noindent\textbf{The correction mechanism matters.}
GRPO + GT-NLL supplies additional ground-truth answers with matched
supervision quotas and weights. Repair w/o deletion retains
verification and correction supervision but resamples the full
history without excluding the failed frame.
ReFiD-GRPO exceeds these controls by 0.75 and 1.17 pp macro mIoU,
respectively, supporting targeted correction beyond additional
supervision or unrestricted resampling.
The Claude-verified variant also improves from 33.13\% to 33.25\%
(see supplementary material).

\begin{table}[t]
\centering
\caption{\textbf{Ablation of temporal learning.} All rows use
the same augmented spatial adapter. SFT denotes temporal SFT
without reinforcement learning.}
\label{tab:repair_controls}
\begingroup
\small
\setlength{\tabcolsep}{4pt}
\renewcommand{\arraystretch}{1.08}
\begin{tabular*}{\columnwidth}{@{\extracolsep{\fill}}lrrr@{}}
\toprule
Temporal training & FrameHit & Micro & Macro \\
\midrule
SFT & 69.68 & 35.29 & 34.87 \\
GRPO & 68.11 & 34.52 & 34.41 \\
\textbf{ReFiD-GRPO} & \textbf{72.20} & \textbf{36.19} & \textbf{35.61} \\
\midrule
GRPO + GT-NLL & 70.55 & 35.32 & 34.86 \\
Repair w/o deletion & 69.68 & 35.16 & 34.44 \\
\bottomrule
\end{tabular*}
\endgroup
\end{table}

\subsection{Analysis and Discussion}
\label{sec:exp_analysis}
\label{sec:qualitative_analysis}

\noindent\textbf{Evidence coverage leaves a retrieval gap.}
Of the 1,151 positive slots, 1,117 contain valid evidence in the
sampled input (Fig.~\ref{fig:query_evidence}). SayCan+ selects
valid frames for 831, leaving 286 reachable slots unresolved,
in addition to the 34 without valid sampled evidence. Under this
input budget, choosing among observed frames remains a larger
bottleneck than missing evidence. The 458 slots with valid evidence only in earlier frames isolate cases that require looking back. On this subset, ReFiD-GRPO selects a valid frame for 285 slots (62.23\%), compared with 274 (59.83\%) for augmented SFT.Standard GRPO reaches 57.42\% on these same slots, below its SFT starting point.

\noindent\textbf{Valid evidence does not guarantee accurate grounding.}
Relative to augmented SFT, ReFiD-GRPO recovers 40 frame hits and
loses 11. Newly recovered \actionable{} slots attain 61.66\%
mean IoU, compared with 28.25\% for \infeasible{}.
For \infeasible{}, frame hits increase from 137 to 141, yet mIoU
falls from 35.21\% to 34.24\%. Eight new hits add 1.20~pp to state
mIoU and four lost hits cost 0.94~pp. Poorer boxes on slots where
both policies select valid frames cost a further 1.23~pp
(supplementary Fig.~S11).Supplementary Fig.~S12 illustrates both outcomes. When the wearer asks for somewhere to sit, ReFiD-GRPO retrieves a valid view of a chair, which the fixed grounder localizes at 95.6\% IoU. For a request to serve food, both selected frames show the target plate, yet the same grounder boxes a neighboring object in the second view. IoU
falls from 82.4\% to zero.
The frame reward gives both plate views equal credit, although only one
lets the fixed grounder locate the plate.

\noindent\textbf{Joint and Separate.}
All ten MLLM configurations achieve higher macro mIoU under Separate
(supplementary Table~S2). GPT-6-Sol rises from 16.82\% to 25.65\%.
Separate provides the target state and requests one prediction at a
time, so either change may contribute.

\end{compactheadings}
\section{Conclusion}
\label{sec:conclusion}

IntentVideo brings human commonsense, social constraints, and temporal
validity into egocentric intention grounding. SayCan+ addresses these
requirements through state-contrastive insertion augmentation and
ReFiD-GRPO. Controlled comparisons support both components, while the
remaining gap between valid evidence selection and accurate localization
identifies a direction for improvement. Future work can jointly optimize
these decisions and extend evaluation to abstention when no qualifying
object exists. Together, the benchmark and framework support assistants
that connect everyday needs with appropriate choices.

\clearpage
\section*{LLM Usage Statement}
LLMs were used to assist with language polishing,
grammatical corrections, and improving the clarity
of the manuscript. All research ideas, experimental
designs, analyses, and conclusions were developed
and verified by the authors. The authors take full
responsibility for the content of this paper.

{
    \small
    \bibliographystyle{ieeenat_fullname}
    \bibliography{references}
}

\clearpage
\newgeometry{left=0.8125in,right=0.8125in,top=0.9in,bottom=0.72in}
\onecolumn
\begingroup
\setlength{\parindent}{0pt}
\setlength{\parskip}{3pt}
\fontencoding{T1}\fontsize{10}{12}\selectfont
\raggedbottom
\begin{center}
{\large\bfseries SayCan+: Equip Your Buddy Assistant with Human\\Commonsense and Social Knowledge}\par
\medskip
{\normalsize Supplementary Material}
\end{center}
\section*{A. IntentVideo Annotations and Quality Assurance}

A request such as ``What can I use to fry an egg?'' tells us what a tool must do. It leaves open whether the particular pan in view can be used now. IntentVideo links the wearer's request to an object, its availability at the time of asking, and the observations that still support that judgment. The annotations record what would make an object usable or what prevents its use.

\noindent\includegraphics[width=\linewidth]{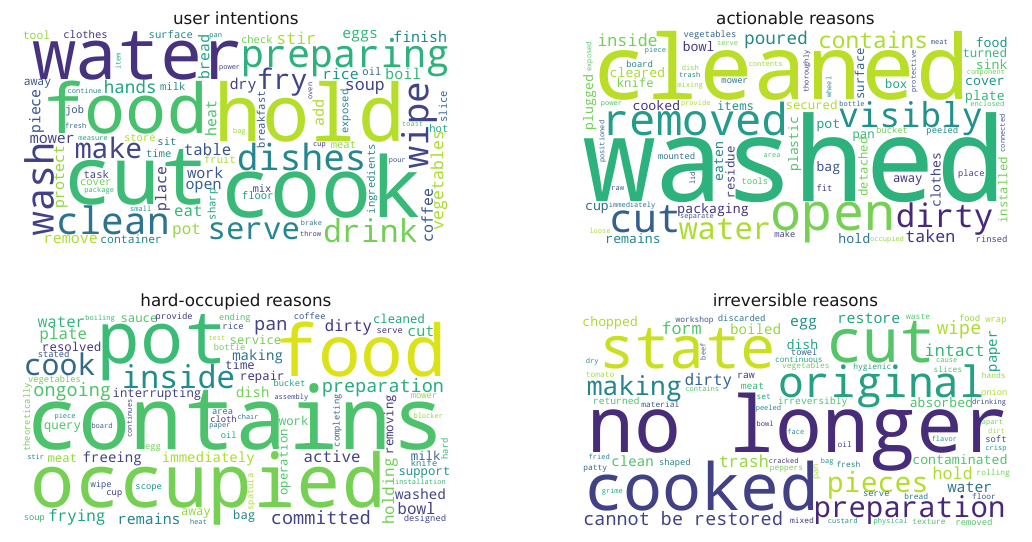}\par

{\small Figure S1. \textbf{The language of needs and constraints.} Each panel shows its 76 most frequent terms by document count. The first uses queries, and the other three use the reasons recorded for individual object--state groups. Larger type marks more frequent terms within a panel. Color and orientation separate neighboring words.\par}
\smallskip

\noindent\begin{minipage}[t]{0.482\linewidth}

\textbf{What people ask for}

Forms of\textit{ cook},\textit{ cut} and\textit{ hold} appear in 314, 291 and 277 of the 3,916 queries. The reasons describe the condition of particular instances. Forms of \textit{wash} occur in 478 of the 1,252 ACTIONABLE reasons. A speaker can omit the relevant object's name while expressing a need that depends on whether it is clean, occupied or intact.

\textbf{How the clouds are counted}

We use the benchmark's English queries and reasons. We group inflections by English Porter stem, count each stem at most once per document, and display its most frequent surface form by document count. We exclude stopwords and generic request wording and preserve the phrases\textit{ no longer} and\textit{ cannot be restored}.

\end{minipage}\hfill
\begin{minipage}[t]{0.482\linewidth}

\textbf{Dataset coverage}

The 832 video tasks span 99.65 hours across EPIC-KITCHENS (351), Ego4D (444) and HD-EPIC (37). Video duration ranges from 6.33 seconds to nearly an hour, with a median of 338.75 seconds. Multiple queries can refer to one video. Each query can have positive targets in more than one state. Table S1. \textbf{Video tasks, queries and positive query--state pairs.} A pair is counted once even when several objects qualify.

\begingroup\footnotesize
\setlength{\tabcolsep}{3pt}
\noindent\begin{tabular*}{\linewidth}{@{\extracolsep{\fill}}lrrrrr@{}}
\toprule
Partition & Tasks & Queries & Ready & Act. & Inf. \\
\midrule
Train & 416 & 1,958 & 1,285 & 555 & 336 \\
Validation & 208 & 918 & 615 & 261 & 147 \\
Test & 208 & 1,040 & 667 & 296 & 188 \\
\midrule
Total & 832 & 3,916 & 2,567 & 1,112 & 671 \\
\bottomrule
\end{tabular*}\par\endgroup

\end{minipage}\par
\smallskip

\clearpage
\subsection*{A.1. When a Relevant Object Is Infeasible}

\textit{Infeasible} \textit{for} \textit{this} \textit{intention} means that this particular object cannot fulfill the request under the observed constraints, even after reasonable preparation. Both kitchen records in Fig. S2 give exactly the same object name, \textit{pan}. That name explains why each instance is a candidate for cooking. The request and the scene determine whether the assistant can recommend it.

\noindent\includegraphics[width=\linewidth]{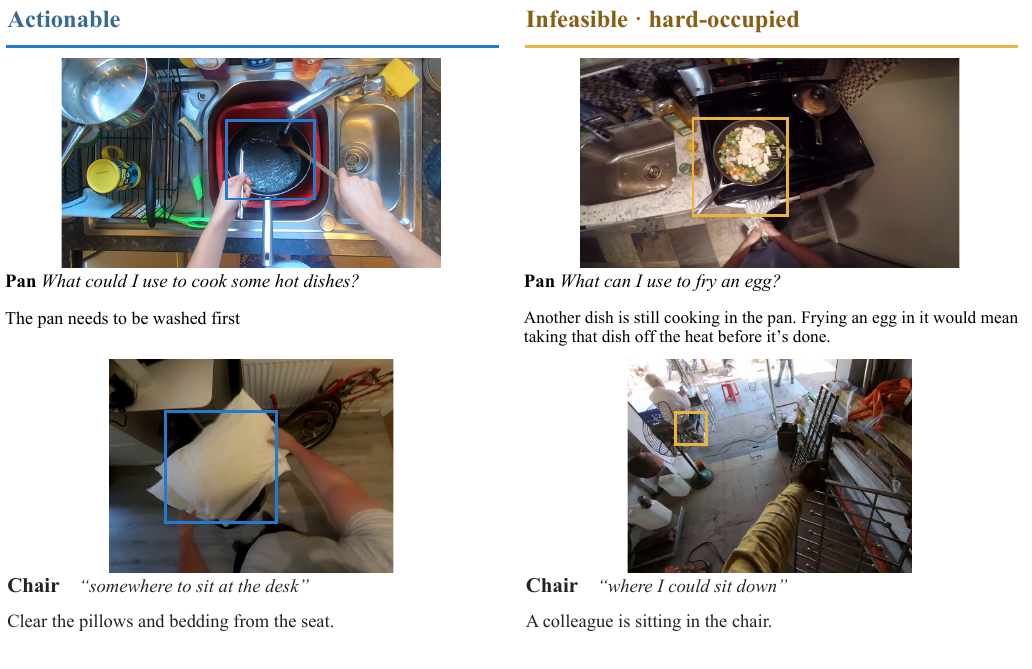}\par

{\small Figure S2. \textbf{Same object type, different availability.} Each row shows two independent real episodes. Italics quote the corresponding requests. A blue box marks an instance that becomes usable after preparation. A gold box marks one whose requested use conflicts with an ongoing activity. The person using the workshop chair is part of the evidence.\par}
\smallskip

\noindent\begin{minipage}[t]{0.482\linewidth}

\textbf{What counts as preparation?}

An instance is READY if ordinary pickup or direct operation suffices. An ACTIONABLE instance needs an enabling action that is reasonable given the scene, the user's goal and the available time. Clearing bedding from a chair frees the seat. Similarly, a pan in the sink can be washed. ``Something to cook in'' identifies the intended function while leaving the particular pan's state unresolved.

\textbf{Physical occupation}

A surface can be occupied yet easily cleared. Moving an idle item or lifting a bowl off a scale is a plausible preparation when it leaves the surrounding activity intact. Diverting a pan while another dish is cooking would interrupt a task already in progress. The latter is\textit{ hard-occupied} for the proposed use.

\end{minipage}\hfill
\begin{minipage}[t]{0.482\linewidth}

\textbf{Social occupation}

The workshop chair is also hard-occupied. Its occupant gives the assistant a reason to seek another seat. Asking the colleague to give it up would impose on another person. This is one way social knowledge enters grounding through visible interactions. A hand touching a chair, without evidence of competing use, would not establish the same constraint.

\textbf{An intention-specific judgment}

The benchmark uses ordinary expectations for the stated situation. Each preparation or constraint reason ties the decision to an observable condition. A request can admit several appropriate instances, and evaluation accepts any annotated instance in the requested state. Conditions such as ``right away'' or ``at the same time'' can change which instances qualify.

\end{minipage}\par
\smallskip

\clearpage
\subsection*{A.2. Reading Actionable Hops and Irreversible Constraints}

A hop is a preparation step that makes the target usable for the request. Figure S3 pairs each request with the visual condition and the steps recorded in its reason.

\noindent\includegraphics[width=\linewidth]{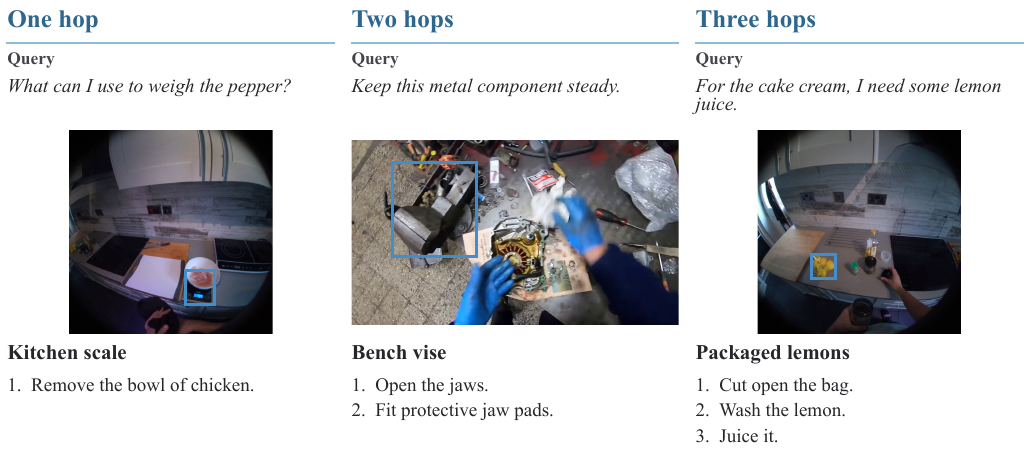}\par

{\small \textbf{Figure S3. Preparation depends on the query.} The scale and vise carry the one-hop and two-hop labels. The lemon's recorded reason specifies three hops within the \textit{single-multi hops} category.\par}
\smallskip

\noindent\begin{minipage}[t]{0.482\linewidth}

\textbf{Counting hops}

Of the 1,252 ACTIONABLE object--state groups, 1,098 carry the one-hop label, 123 the two-hop label, and 31 the\textit{ single-}\textit{multi} \textit{hops} label. The three hops shown for the lemon describe this particular example. Repeating an enabling action on several unused plugs can still be recorded as one hop.

\end{minipage}\hfill
\begin{minipage}[t]{0.482\linewidth}

\textbf{What makes a constraint irreversible?}

The intended use may require an intact shell, an original shape or a material still suitable for food. Once an egg has been cracked, the same contents cannot become a whole, shell-on boiled egg. A bag discarded among workshop waste is unsuitable for carrying bread. A fixed constraint can also arise from an object's role: the recycling bin in Fig. S13 cannot receive kitchen waste even if emptied. The question is whether reasonable preparation can restore the property the request requires.

\end{minipage}\par
\smallskip
\noindent\includegraphics[width=\linewidth]{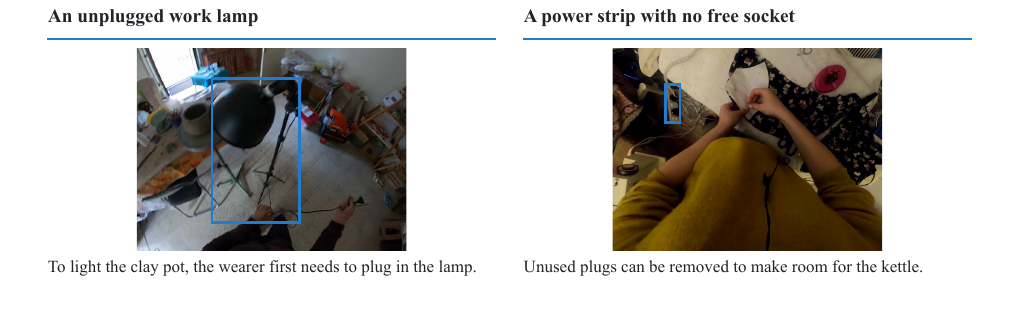}\par

{\small Figure S4. \textbf{A physical obstacle can often be removed.} The human reasons identify a practical enabling step for each target. The occupied sockets on the right can be freed by removing unused plugs. The commitment of the current user or activity determines whether occupation is a hard constraint.\par}
\smallskip

\clearpage
\subsection*{A.3. Which Observations Still Count?}

For a given physical instance and intention, the\textit{ latest continuous state episode} starts at the most recent change into the state that holds when the query is issued, or at the first available observation if the state already holds. Any supplied frame with a valid target box within that episode may support the answer. A clear older image can establish the object's identity while being obsolete as evidence of its availability.

\noindent\includegraphics[width=\linewidth]{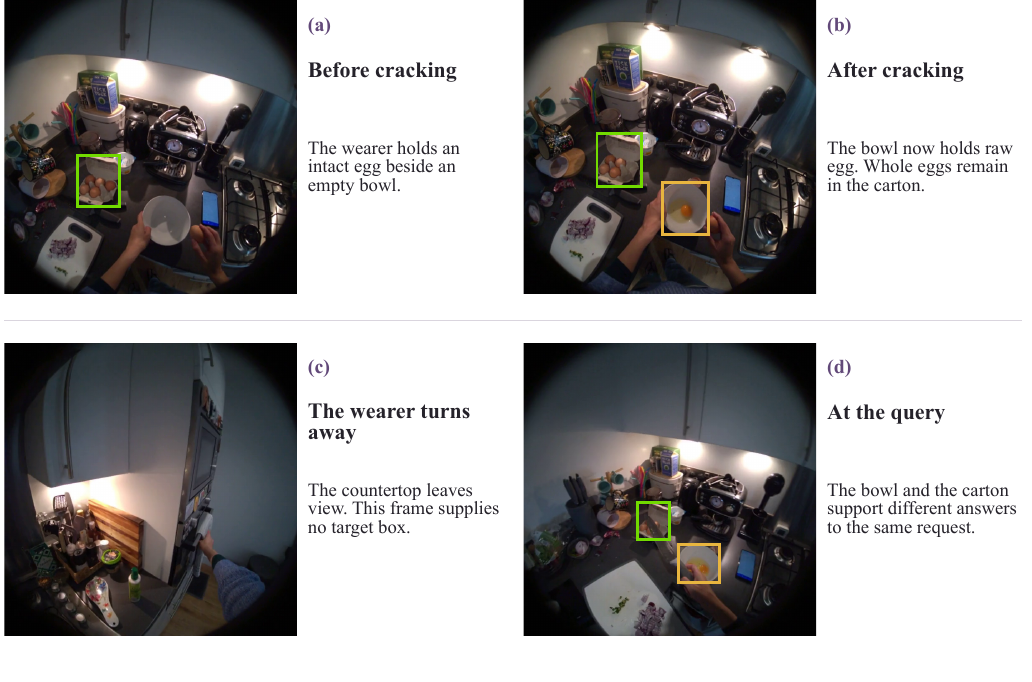}\par

{\small Figure S5. \textbf{``I'd like to prepare some boiled eggs.''} Four chronological frames from one annotated recording. The carton of intact eggs (green) and the cracked egg in the bowl (gold) are separate targets for this request. The first frame shows the egg in hand beside an empty bowl. The later gold boxes localize the contents after cracking. During the intervening look away, neither target has a box.\par}
\smallskip

\noindent\begin{minipage}[t]{0.482\linewidth}

\textbf{A change of state}

The intact egg in the wearer's hand in (a) cannot establish the later usability of the contents in the bowl. In (b), the yolk is visible there. That observation can support the INFEASIBLE response at (d). Other eggs in the carton still qualify as READY. The two annotations refer to different instances at the same query time.

\textbf{A change of viewpoint}

The camera movement in (c) changes visibility. It gives no evidence that the egg in the bowl has changed state. A frame without a visible target supplies no spatial evidence, but an earlier visible frame can remain valid.

\end{minipage}\hfill
\begin{minipage}[t]{0.482\linewidth}

\textbf{Returning to a previous state}

Consider a pan that is empty, then used to cook, then emptied and cleaned. For a query issued after cleaning, only the final continuous ready episode supplies ready evidence for that pan. The first empty view predates the intervening use. This illustrative sequence explains why matching a state label alone can admit stale evidence.

\textbf{How evidence is reviewed}

Humans specify the intended use, query time, state, and preparation or constraint reason where applicable. Human-selected anchors initialize SAM 3.1 tracking. Review checks the propagated boxes for target identity, drift and temporal scope. The export contains 3,248 READY, 1,252 ACTIONABLE and 781 INFEASIBLE object--state groups. Of the last 781, 668 are hard-occupied and 113 irreversible.

\end{minipage}\par
\smallskip

\clearpage
\section*{B. Evaluation Protocol and Model Prompts}

Each query supplies an intention and up to 32 uniformly sampled frames from the preceding 135 seconds, ending at the query frame. The window starts at time zero for shorter histories. The model receives the frame identifiers and timestamps. Object names, reasons, valid frame labels and reference boxes are reserved for supervision or scoring.

\subsection*{B.1. Zero-Shot Grounding}

Joint requests all three states in one response. Separate requests one state per call. The evaluator combines the shared system instructions below with the continuation for the selected setting.

\begin{supprompt}
\noindent \textbf{Shared system instructions}\newline{}
You assist the camera wearer using time-ordered egocentric frames. "I/my" refers to the wearer.\newline{}
Identify observed objects whose type and function could fulfill the intention, ignoring current condition or availability only when\newline{}
selecting candidates. Do not confuse contextual objects with intended targets.\newline{}
Classify each candidate at query time:\newline{}
\textbf{READY:} directly usable without preparation; ordinary pickup, movement or operation still counts if already suitable.\newline{}
\textbf{ACTIONABLE:} unsuitable now, but a few practical preparations can enable the intended use with reasonable effort, time,\newline{}
complexity and resources.\newline{}
\textbf{INFEASIBLE:} a candidate that cannot satisfy the intention now or after reasonable preparation, including irreversible changes or\newline{}
hard occupation.\newline{}
Follow each physical object's latest continuous category episode. Exclude earlier episodes even with the same label. Viewpoint,\newline{}
movement or occlusion alone does not change category unless suitability or availability changes.\newline{}
Choose any supplied frame within that latest episode at or before query time, not necessarily its first or last. Prefer clear, complete\newline{}
views with little blur or occlusion.\par
\end{supprompt}
\begin{supprompt}
\noindent \textbf{System continuation by evaluation setting}\par

\noindent\begin{minipage}[t]{0.482\linewidth}
\noindent \textbf{Joint}\newline{}
Return exactly one JSON object and no additional text. Its three\newline{}
mandatory keys are "ready", "actionable", and "infeasible".\newline{}
Decide each value separately: null or one prediction object.\newline{}
Always include "ready", "actionable", and "infeasible" exactly\newline{}
once. A null value is an explicit decision that no candidate\newline{}
qualifies for that category; never omit a key. If a category is\newline{}
non-null, its value must be an object containing exactly\newline{}
"frame\_id" and "bbox" in this form:\newline{}
\{"frame\_id": "Fxxx", "bbox": [x\_min, y\_min, x\_max, y\_max]\}\newline{}
Copy "frame\_id" exactly from one of the supplied frame ID\newline{}
strings, preserving the uppercase F and zero padding, for\newline{}
example "F003". "Fxxx" only illustrates the required format;\newline{}
replace it with an actual supplied frame ID. Never output a\newline{}
numeric frame index. One physical object cannot appear in\newline{}
multiple categories.\newline{}
Give a tight visible-object bbox as four numbers\newline{}
[x\_min,y\_min,x\_max,y\_max], normalized to [0,1000] from\newline{}
top-left to bottom-right; x\_min\textless{}x\_max, y\_min\textless{}y\_max.\newline{}
Preserve the original intention.\par
\end{minipage}\hfill
\begin{minipage}[t]{0.482\linewidth}
\noindent \textbf{Separate}\newline{}
Return only the requested category: \{target\_category\}. Select at\newline{}
most one object whose latest episode belongs to it.\newline{}
Return exactly one JSON object and no additional text, in\newline{}
exactly one of these forms:\newline{}
\{"prediction": null\}\newline{}
\{"prediction": \{"frame\_id": "Fxxx", "bbox": [x\_min, y\_min,\newline{}
x\_max, y\_max]\}\}\newline{}
Always include "prediction" exactly once. A null value is an\newline{}
explicit decision that no candidate qualifies for the requested\newline{}
category; never omit the key. A non-null "prediction" must\newline{}
contain exactly "frame\_id" and "bbox".\newline{}
Copy "frame\_id" exactly from one of the supplied frame ID\newline{}
strings, preserving the uppercase F and zero padding, for\newline{}
example "F003". "Fxxx" only illustrates the required format;\newline{}
replace it with an actual supplied frame ID. Never output a\newline{}
numeric frame index.\newline{}
Give a tight visible-object bbox as four numbers\newline{}
[x\_min,y\_min,x\_max,y\_max], normalized to [0,1000] from\newline{}
top-left to bottom-right; x\_min\textless{}x\_max, y\_min\textless{}y\_max.\newline{}
Preserve the original intention.\par
\end{minipage}\par
\smallskip
\end{supprompt}
\begin{supprompt}
\noindent \textbf{User message for both settings}\par

\noindent\begin{minipage}[t]{0.482\linewidth}
\noindent \textbf{For each observation, in time order}\newline{}
[\{sample\_id\} | timestamp=\{timestamp:.6f\}s]\newline{}
\textless{}image\textgreater{}\par
\end{minipage}\hfill
\begin{minipage}[t]{0.482\linewidth}
\noindent \textbf{After the last image}\newline{}
Query time: \{query\_timestamp:.6f\} seconds.\newline{}
User intention: \{query\_text\}\par
\end{minipage}\par
\smallskip
\end{supprompt}

\clearpage
\subsection*{B.2. Temporal and Spatial Adapter Prompts}

The temporal adapter uses the first four shared system paragraphs in Sec. B.1, followed by the instruction below. Its user message has the same frame headers, images, query time and intention. Temporal SFT, GRPO and repair use the same system text. A repair retry removes the failed frame and its header while preserving all other identifiers.

\begin{supprompt}
\noindent \textbf{Temporal adapter for frame selection}\newline{}
Return only the requested category: \{target\_category\}. Identify the single most suitable observed object whose latest episode belongs\newline{}
to this category.\newline{}
Infer the explicit object type using the original intention, the supplied visual frames, and the requested target category.\newline{}
Select exactly one supplied frame showing a qualifying object in its latest continuous episode of the requested target category. Prefer\newline{}
a clear view that shows the object and its condition. Use the supplied Fxxx identifier. Return exactly one JSON object with exactly\newline{}
one key:\newline{}
\{"frame\_id":"F000"\} Use the actual selected identifier, not the example value. If no qualifying frame can be identified, return\newline{}
\{"frame\_id":null\}. Do not output an object name, bounding box, timestamp, explanation or extra keys. Preserve the original intention.\par
\end{supprompt}

The spatial adapter receives the selected image. Both passes start with the inputs below. The object type returned by the naming pass fills the grounding pass's user message.

\begin{supprompt}
\noindent \textbf{Inputs shared by both spatial passes}\newline{}
\textbf{System}\newline{}
You assist the camera wearer using a single egocentric image. "I/my" refers to the wearer.\newline{}
Identify observed objects whose type and function could fulfill the intention, ignoring current condition or availability only when\newline{}
selecting candidates. Do not confuse contextual objects with intended targets.\newline{}
Classify each candidate based on the visible situation in the supplied image:\newline{}
\textbf{READY:} directly usable without preparation; ordinary pickup, movement or operation still counts if already suitable.\newline{}
\textbf{ACTIONABLE:} unsuitable now, but a few practical preparations can enable the intended use with reasonable effort, time,\newline{}
complexity and resources.\newline{}
\textbf{INFEASIBLE:} a candidate that cannot satisfy the intention now or after reasonable preparation, including irreversible changes or\newline{}
hard occupation.\newline{}
Judge object suitability using the supplied image and available visual evidence. Do not assume unseen temporal changes.\newline{}
Return only the requested category: \{target\_category\}. Select at most one object that qualifies for it.\newline{}
\textbf{User}\newline{}
[Single egocentric image]\newline{}
\textless{}image\textgreater{}\newline{}
User intention: \{query\_text\}\par
\end{supprompt}
\begin{supprompt}
\noindent \textbf{Instructions for each spatial pass}\par

\noindent\begin{minipage}[t]{0.482\linewidth}
\noindent \textbf{Pass 1.} \textbf{Object naming}\newline{}
Infer the explicit object type using the original intention, the\newline{}
supplied image, and the requested target category.\newline{}
Return only the object type as a short English noun phrase. If no\newline{}
qualifying object can be identified, return NONE.\newline{}
Do not output frame IDs, bounding boxes, JSON, explanations,\newline{}
or additional text.\newline{}
Preserve the original intention.\par
\end{minipage}\hfill
\begin{minipage}[t]{0.482\linewidth}
\noindent \textbf{Pass 2.} \textbf{Spatial grounding}\newline{}
Return exactly one JSON object and no additional text, in\newline{}
exactly one of these forms:\newline{}
\{"prediction": null\}\newline{}
\{"prediction": \{"bbox": [x\_min, y\_min, x\_max, y\_max]\}\}\newline{}
Always include "prediction" exactly once. A null value is an\newline{}
explicit decision that no candidate qualifies for the requested\newline{}
category; never omit the key. A non-null "prediction" must\newline{}
contain exactly "bbox".\newline{}
Give a tight visible-object bbox as four numbers\newline{}
[x\_min,y\_min,x\_max,y\_max], normalized to [0,1000] from\newline{}
top-left to bottom-right; x\_min\textless{}x\_max, y\_min\textless{}y\_max.\newline{}
Preserve the original intention.\par
\end{minipage}\par
\smallskip
\noindent \textbf{User continuation for Pass 2}\newline{}
The target object type identified in the preceding reasoning step is: \{object\_type\}.\newline{}
Where can I locate \{object\_type\} in the image?\newline{}
Ground this object type according to the original intention and requested target category.\newline{}
Return only the original prediction JSON.\par
\end{supprompt}

\clearpage
\subsection*{B.3. Joint Evaluation Results}

Joint evaluation requires a model to ground candidates in all three availability states in one response. Table S2 uses the same histories, positive-slot denominators and state-valid grounding criterion as the Separate results in the main paper.

{\small Table S2. \textbf{Joint baseline results on IntentVideo.} MLLMs predict all three states in one response. Detectors share one state-agnostic prediction. Scores are percentages. R@\textit{\ensuremath{\tau}} is the fraction of positive slots with valid grounding at IoU\textit{ \ensuremath{\geq}}\textit{\ensuremath{\tau}}. T/NT denotes thinking/non-thinking. Bold marks the best MLLM score.\par}
\smallskip
\begingroup\scriptsize
\setlength{\tabcolsep}{2.3pt}
\noindent\resizebox{\linewidth}{!}{%
\begin{tabular}{@{}l*{14}{r}@{}}
\toprule
Model & \multicolumn{4}{c}{Ready} & \multicolumn{4}{c}{Actionable} & \multicolumn{4}{c}{Infeasible} & \multicolumn{2}{c}{Overall mIoU} \\
\cmidrule(lr){2-5}\cmidrule(lr){6-9}\cmidrule(lr){10-13}\cmidrule(l){14-15}
 & R@.3 & R@.5 & R@.7 & mIoU & R@.3 & R@.5 & R@.7 & mIoU & R@.3 & R@.5 & R@.7 & mIoU & Micro & Macro \\
\midrule
\multicolumn{15}{c}{\textit{Closed-source Models}} \\
\midrule
GPT-6-Sol & \textbf{40.93} & \textbf{35.83} & \textbf{26.09} & \textbf{32.35} & \textbf{20.27} & \textbf{17.23} & \textbf{13.18} & \textbf{16.26} & 2.66 & 1.06 & 0.53 & 1.86 & \textbf{23.23} & \textbf{16.82} \\
GPT-5.6-Terra & 24.14 & 11.84 & 3.30 & 15.65 & 16.55 & 12.50 & 5.41 & 12.01 & \textbf{8.51} & \textbf{4.79} & \textbf{2.13} & \textbf{5.43} & 13.04 & 11.03 \\
GLM-5.3-Flash & 32.08 & 25.34 & 13.94 & 23.01 & 8.78 & 7.77 & 4.73 & 6.57 & 1.06 & 1.06 & 0.53 & 0.84 & 15.16 & 10.14 \\
\multicolumn{15}{c}{\textit{Open-source Models}} \\
\midrule
Qwen2.5-VL-7B-Instruct & 1.05 & 0.00 & 0.00 & 0.89 & 0.00 & 0.00 & 0.00 & 0.17 & 0.53 & 0.00 & 0.00 & 0.20 & 0.59 & 0.42 \\
Qwen3-VL-8B-Instruct & 8.70 & 4.50 & 1.50 & 6.00 & 5.07 & 1.35 & 0.00 & 3.33 & 1.06 & 0.00 & 0.00 & 0.58 & 4.43 & 3.30 \\
InternVL3.5-8B (NT) & 0.15 & 0.00 & 0.00 & 0.85 & 0.68 & 0.00 & 0.00 & 1.04 & 0.00 & 0.00 & 0.00 & 0.00 & 0.76 & 0.63 \\
Qwen3.5-9B (NT) & 3.30 & 1.05 & 0.45 & 2.89 & 3.72 & 2.36 & 0.00 & 2.53 & 1.60 & 1.06 & 0.00 & 1.57 & 2.58 & 2.33 \\
InternVL3.5-8B (T) & 0.75 & 0.15 & 0.00 & 1.44 & 0.00 & 0.00 & 0.00 & 0.53 & 0.00 & 0.00 & 0.00 & 0.09 & 0.99 & 0.69 \\
Qwen3-VL-8B (T) & 9.00 & 3.00 & 0.75 & 6.37 & 5.74 & 4.39 & 0.68 & 4.09 & 0.00 & 0.00 & 0.00 & 0.00 & 4.74 & 3.49 \\
Qwen3.5-9B (T) & 11.09 & 4.35 & 0.90 & 7.59 & 2.03 & 0.00 & 0.00 & 1.03 & 0.00 & 0.00 & 0.00 & 0.00 & 4.66 & 2.87 \\
\multicolumn{15}{c}{\textit{Detection Models}} \\
\midrule
GroundingDINO-Base & 3.15 & 2.55 & 2.25 & 3.22 & 12.16 & 11.82 & 10.81 & 10.83 & 18.62 & 12.77 & 8.51 & 13.64 & 6.88 & 9.23 \\
OWLv2-Base & 7.50 & 6.60 & 4.95 & 6.35 & 11.15 & 8.78 & 7.43 & 8.99 & 19.68 & 10.11 & 5.32 & 12.65 & 8.06 & 9.33 \\
Florence-2-Large-FT & 5.70 & 4.95 & 4.35 & 4.90 & 11.82 & 11.49 & 9.46 & 10.36 & 14.89 & 10.64 & 7.45 & 11.39 & 7.36 & 8.88 \\
\bottomrule\end{tabular}}\par\endgroup

\textbf{Comparison} \textbf{with} \textbf{Separate.} All ten MLLM configurations measured in both settings obtain higher macro mIoU under Separate. GPT-6-Sol improves from 16.82\% in Joint to 25.65\% in Separate, a gain of 8.83 percentage points. Qwen3.5-9B (T) improves from 2.87\% to 8.37\%. Under Joint, Infeasible mIoU ranges from 0.00\% to 5.43\% across the measured MLLMs. These results illustrate the difficulty of grounding objects while making all three availability judgments together.

\textbf{Coverage.} Each measured setting covers 1,040 queries and 1,151 positive query--state slots, comprising 667 Ready, 296 Actionable and 188 Infeasible. The detection models reuse a state-agnostic prediction for all three categories, as in the main table.

\clearpage
\section*{C. State-Contrastive Insertion Augmentation}

An unoccupied pan and a pan already cooking another dish can both match a request by object type. Each accepted edit retains an original READY target and adds an ACTIONABLE or INFEASIBLE instance under the same intention. State-Verify assesses the proposed availability contrast under the intended query. After editing, visual review checks target preservation, inserted-state cues, and image integrity.

\noindent\includegraphics[width=\linewidth]{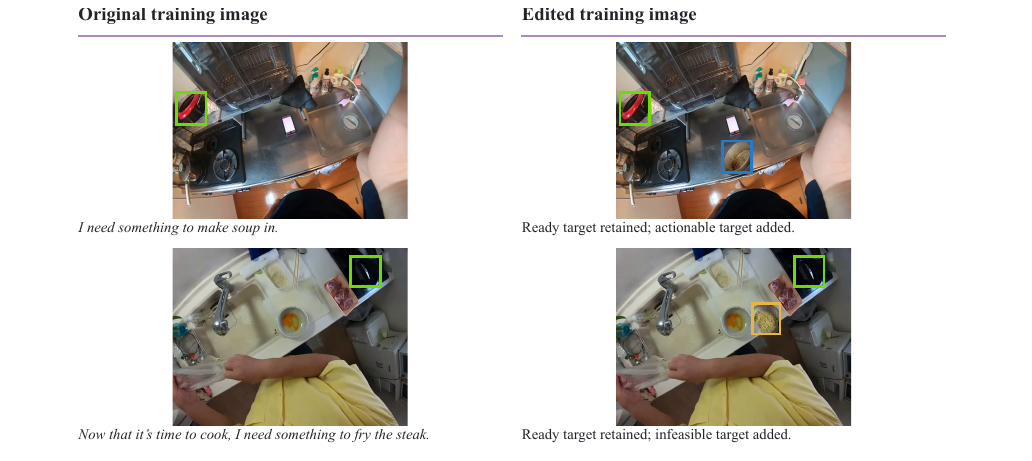}\par

{\small Figure S6. \textbf{Two accepted training edits.} Each edited image contains a retained READY instance (green) and an added target (blue for ACTIONABLE, gold for INFEASIBLE). The boxes come from the spatial training annotations.\par}
\smallskip

\noindent\begin{minipage}[t]{0.482\linewidth}

\textbf{How an edit becomes supervision}

The human-verified export contains 351 images covering 266 original READY slots. They add 217 ACTIONABLE and 134 INFEASIBLE targets. Replacing each covered slot once and counting both targets in every edit gives 2\textit{,}044\textit{ \ensuremath{-}}266 + 2(351) = 2\textit{,}480 spatial slot examples. Each produces a naming record and a grounding record, for 4,960 records in total. The temporal adapter receives real video histories.

\end{minipage}\hfill
\begin{minipage}[t]{0.482\linewidth}

\textbf{Holding the evidence frame fixed}

Changing only the spatial checkpoint gains 2.36 points on the base model's frames and 2.74 on the augmented model's frames. Of the first gain, 2.14 points come from slots whose spatial output changed from invalid to valid. Gains can therefore reflect both a usable response and the quality of the grounding it contains.

\end{minipage}\par
\smallskip

\clearpage
\subsection*{C.1. A Common Pipeline with Alternative State-Verify Choices}

All configurations follow the pipeline in Fig. 5 of the main paper, varying only State-Verify: Human, Claude Opus 5.5, Kimi-K3 or Gemini-4-Argon. They use identical preparation, screening and candidate evidence before this stage, and the same processing procedure afterward.

\textbf{1. Prepare evidence and apply Reason Filter.} From original training videos and annotations, extract frames and boxes, generate object names, and group candidates by category, scene and state. Gemini-4-Argon performs Reason Filter.

\textbf{2. Apply Gate1 and select the best two donors.} Sample up to eight eligible donors and extract their foregrounds with SAM2. Gemini-4-Argon performs the initial foreground screening (Gate1 / Foreground Check), then selects the best two passing donors (or all if fewer remain). These same candidates enter every State-Verify configuration.

\textbf{3. Perform State-Verify.} Human or the selected model assesses the same donor evidence under the same target intention and state criterion. Each configuration retains its own verified donors. Differences in these judgments produce different accepted donor sets for subsequent processing.

\textbf{4. Generate and validate the training examples.} For each configuration, Gemini-4-Argon selects positions for its verified donors, followed by FLUX editing and Gemini-4-Argon visual review, with repair or rejection as in Fig. 5. Accepted images retain the Ready target and add an Actionable or Infeasible instance. Their naming/grounding labels train the spatial adapter; the corresponding checkpoint initializes the temporal adapter, trained on real videos with the spatial adapter fixed.

\textbf{Accepted outputs.} Applying this pipeline with Human, Gemini, Claude and Kimi State-Verify yields 351, 654, 745 and 964 images. Counts reflect donor decisions and subsequent acceptance. Human351 is the complete Human configuration's output used in the main experiments, with 2,480 spatial slots and 4,960 naming/grounding records (Section C).

{\small \textbf{Table S3. State-Verify choices within the same pipeline.} Each configuration uses its own accepted augmentation set and matched adapters. Images counts accepted augmented images, excluding original training images. All configurations use the same 1,151 positive test slots; metrics are percentages. Macro weights the three states equally. Bold marks the best Macro mIoU within each block.\par}
\smallskip
\begingroup\small\setlength{\tabcolsep}{4pt}
\noindent\begin{tabular*}{\linewidth}{@{\extracolsep{\fill}}lrrrrrrr@{}}
\toprule
Configuration & Images & Ready & Act. & Inf. & FrameHit & Micro & Macro \\
\midrule
\multicolumn{8}{l}{\textit{Matched dual SFT}} \\
Base SFT & 0 & 34.26 & 28.68 & 32.07 & 70.98 & 32.46 & 31.67 \\
Human & 351 & 36.26 & 33.15 & 35.21 & 69.68 & 35.29 & \textbf{34.87} \\
Gemini-4-Argon & 654 & 35.18 & 28.65 & 33.03 & 70.37 & 33.15 & 32.29 \\
Claude Opus 5.5 & 745 & 32.99 & 32.30 & 34.10 & 69.24 & 32.99 & 33.13 \\
Kimi-K3 & 964 & 33.01 & 26.62 & 36.11 & 70.89 & 31.87 & 31.91 \\
\multicolumn{8}{l}{\textit{Matched dual SFT + ReFiD-GRPO (60 updates)}} \\
Human & 351 & 37.00 & 35.60 & 34.24 & 72.20 & 36.19 & \textbf{35.61} \\
Claude Opus 5.5 & 745 & 34.16 & 33.13 & 32.47 & 71.33 & 33.62 & 33.25 \\
\bottomrule\end{tabular*}\par\endgroup

\noindent\includegraphics[width=\linewidth]{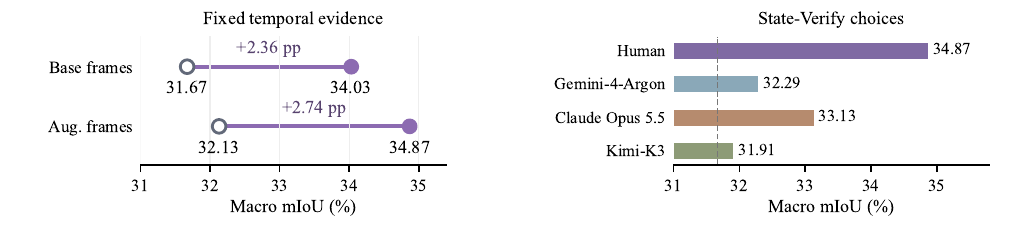}\par

{\small \textbf{Figure S7. Fixed evidence and State-Verify results.} Left: original and augmented spatial adapters use identical frame predictions within each row. Right: matched dual-SFT results for the four State-Verify choices in the same pipeline; the dashed line marks Base SFT.\par}
\smallskip

\textbf{Results.} Human, Gemini, Claude and Kimi exceed Base SFT by 3.21, 0.62, 1.46 and 0.25 percentage points in Macro mIoU. Kimi reaches 36.11\% Infeasible mIoU. With each spatial adapter fixed, 60 ReFiD-GRPO updates improve Human from 34.87\% to 35.61\% Macro mIoU and Claude from 33.13\% to 33.25\%. Gemini and Kimi are reported for SFT only. Accepted datasets differ in content and size, so these results compare pipeline outputs rather than isolate verifier quality.

\clearpage
\section*{D. ReFiD-GRPO and Controlled Comparisons}

Several observations may be equally valid for a single intention. ReFiD-GRPO uses that set to verify a second attempt after an incorrect choice. It then trains the policy to find the verified observation in the original history, the input it will also receive at inference.

\noindent\begin{minipage}[t]{0.482\linewidth}

\textbf{How a correction is obtained}

Four responses are sampled per window. Each earns one for a valid identifier and zero otherwise. The original group supplies the GRPO advantages. For each well-formed wrong choice, a retry removes the selected observation and header. Training annotations verify the retry. Duplicate valid identifiers count once per window.

\textbf{Where the loss is applied}

The auxiliary loss averages answer-token negative log likelihood over verified corrections on the complete history. All eight source windows count in the batch average. A window without a correction contributes zero. The correction weight is 0.02.

\end{minipage}\hfill
\begin{minipage}[t]{0.482\linewidth}

\textbf{Training configuration of the main model}

Both adapters use Qwen3-VL-8B-Thinking, LoRA rank 16, scaling 32, zero dropout, and frozen visual and projector parameters. SFT uses two epochs and global batch eight, with learning rates 2\textit{\ensuremath{\times}}10\textsuperscript{\textit{\ensuremath{-}}}\textsuperscript{4} (spatial) and 10\textsuperscript{\textit{\ensuremath{-}}}\textsuperscript{4} (temporal). Temporal RL uses 472 windows from 392 training queries, with learning rate 10\textsuperscript{\textit{\ensuremath{-}}}\textsuperscript{6}, rollout temperature 0.9, clipping 0.2 and KL coefficient 0.01.

\textbf{What the controls vary}

GRPO uses the original group alone. The Reg-GRPO adaptation uses a regressive objective [1]. GT-NLL supplies ground-truth answers under the recorded supervision quota and weight. The no-deletion control retries with the failed frame still visible. All rows use the same augmented spatial adapter.

\end{minipage}\par
\smallskip

{\small Table S4. \textbf{Temporal refinement on the test set.} FrameHit measures temporal selection. Micro and Macro are end-to-end mIoU (\%).\par}
\smallskip
\begingroup\small\setlength{\tabcolsep}{8pt}
\begin{center}\begin{tabular}{@{}lrrr@{}}
\toprule
Temporal training & FrameHit & Micro & Macro \\
\midrule
SFT with insertion & 69.68 & 35.29 & 34.87 \\
GRPO & 68.11 & 34.52 & 34.41 \\
Reg-GRPO adaptation & 70.37 & 35.18 & 34.70 \\
GRPO + GT-NLL & 70.55 & 35.32 & 34.86 \\
Repair without deletion & 69.68 & 35.16 & 34.44 \\
\textbf{ReFiD-GRPO} & \textbf{72.20} & \textbf{36.19} & \textbf{35.61} \\
\bottomrule\end{tabular}\end{center}\endgroup

\noindent\includegraphics[width=\linewidth]{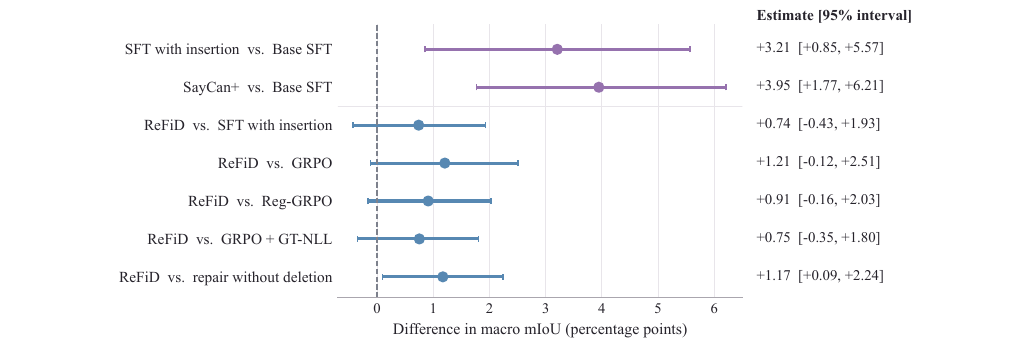}\par

{\small Figure S8. \textbf{Paired test estimates.} Each of 10,000 bootstrap replicates draws 208 video tasks with replacement, carrying all their slots together. Both systems use the same draw. The plot shows percentile intervals at fixed checkpoints.\par}
\smallskip

Insertion gains 3.21 points over Base SFT (95\% interval 0.85 to 5.57). ReFiD adds 0.74 (\textit{\ensuremath{-}}0\textit{.}43 to 1.93). These retrospective, within-benchmark intervals describe task-sampling uncertainty conditional on the reported checkpoints. Each configuration was trained once. The Reg-GRPO adaptation used more updates and retry costs vary across controls.

\clearpage
\section*{E. Temporal Evidence and Grounding Diagnostics}

\noindent\begin{minipage}[t]{0.482\linewidth}

\textbf{What constitutes a correct prediction?}

Each annotated positive query--state pair forms one slot. FrameHit checks whether the predicted identifier belongs to the supplied frames with at least one state-valid target box. The end-to-end score is the maximum IoU with qualifying boxes on that frame. A missing or invalid frame or box scores zero. R@\textit{\ensuremath{\tau}} is the fraction of positive slots reaching IoU\textit{ \ensuremath{\tau}}. Micro mIoU averages slot scores. Macro mIoU gives the three state means equal weight.

\end{minipage}\hfill
\begin{minipage}[t]{0.482\linewidth}

\textbf{When is the query frame sufficient?}

Among 1,151 positive test slots, 659 have valid evidence on the query frame. A further 458 require an earlier supplied observation. The remaining 34 have no valid box in the sampled input and contribute zero to overall performance. Choosing the query frame gives 57.25\% FrameHit. Uniform selection from each actual frame list gives an analytic expectation of 39.65\%.

\end{minipage}\par
\smallskip
\noindent\includegraphics[width=\linewidth]{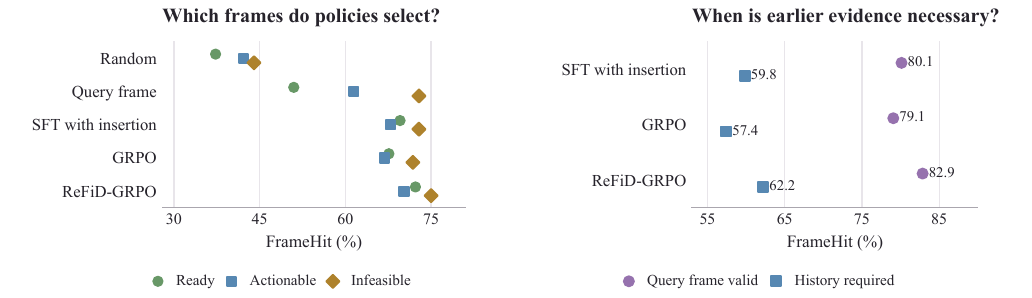}\par

{\small Figure S9. \textbf{Available evidence and selected evidence.} Left: frame-selection references and trained policies, by state. Right: shared subsets defined from annotations before comparing predictions. A query-frame-valid slot can also have earlier valid evidence.\par}
\smallskip

On the 458 slots requiring history, FrameHit is 59.83\% for augmented SFT, 57.42\% for GRPO and 62.23\% for ReFiD. Across all slots, ReFiD reaches 831 valid selections. Of the remaining 320 slots, 286 still have valid evidence somewhere in the supplied history.

\noindent\includegraphics[width=\linewidth]{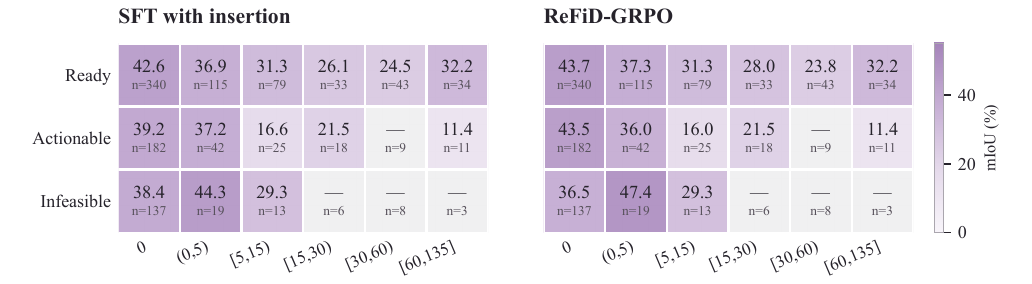}\par

{\small Figure S10. \textbf{Grounding by age of the most recent valid supplied observation.} Age in seconds measures the gap to the query. Both panels use the same slots and scale. Each cell gives its count; groups of fewer than ten display counts alone. Age is undefined for the 34 slots without supplied evidence.\par}
\smallskip

Evidence age measures when the last usable view was available. It is distinct from how long the target was tracked or how long it remained in a particular state. Scenes, target size and visibility can also vary across age bins. The human comparison in the main paper uses a different sample with unrestricted pre-query history. Scores here characterize localization on annotated positives under the stated frame budget.

\clearpage
\subsection*{E.1. How Frame Selection Changes the Final Box}

For each state, mIoU equals the frame-hit fraction times the mean IoU conditional on a frame hit. The first factor measures whether the system found an eligible view. The second reflects how well it localized a target in the views it chose. Figure S11 follows both quantities with the spatial adapter held fixed.

\noindent\includegraphics[width=\linewidth]{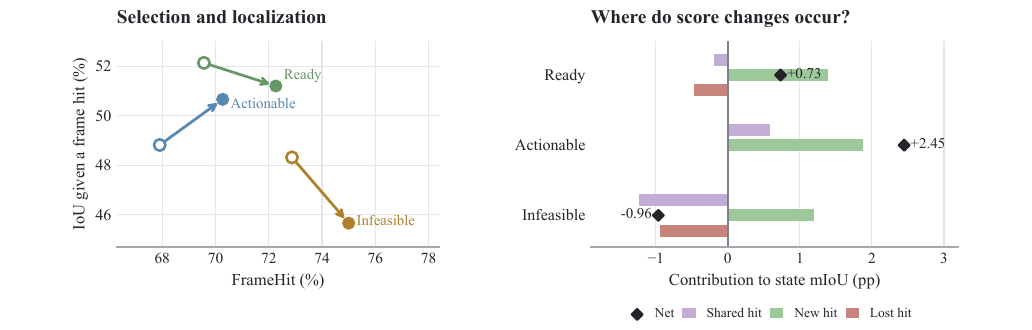}\par

{\small Figure S11. \textbf{From selecting evidence to locating the object.} Arrows join augmented SFT (open) to ReFiD (filled) on their respective hit subsets. The right panel partitions each state mIoU change into shared hits, new hits and lost hits. Diamonds mark the net change.\par}
\smallskip

\noindent\begin{minipage}[t]{0.482\linewidth}

\textbf{Recovered views}

ReFiD gains 40 frame hits and loses 11 relative to augmented SFT. Nine newly recovered ACTIONABLE slots attain a mean IoU of 61.66\%. Eight newly recovered INFEASIBLE slots attain 28.25\%. Finding a valid observation creates an opportunity for localization whose value depends on the view selected.

\end{minipage}\hfill
\begin{minipage}[t]{0.482\linewidth}

\textbf{Why the Infeasible result differs}

INFEASIBLE frame hits rise from 137 to 141 out of 188, while state mIoU moves from 35.21\% to 34.24\%. The eight recovered hits contribute +1\textit{.}20 points to state mIoU. Four lost hits contribute \textit{\ensuremath{-}}0\textit{.}94, and changes on shared-hit slots contribute\textit{ \ensuremath{-}}1\textit{.}23. All differences use unrounded scores.

\end{minipage}\par
\smallskip
\noindent\includegraphics[width=\linewidth]{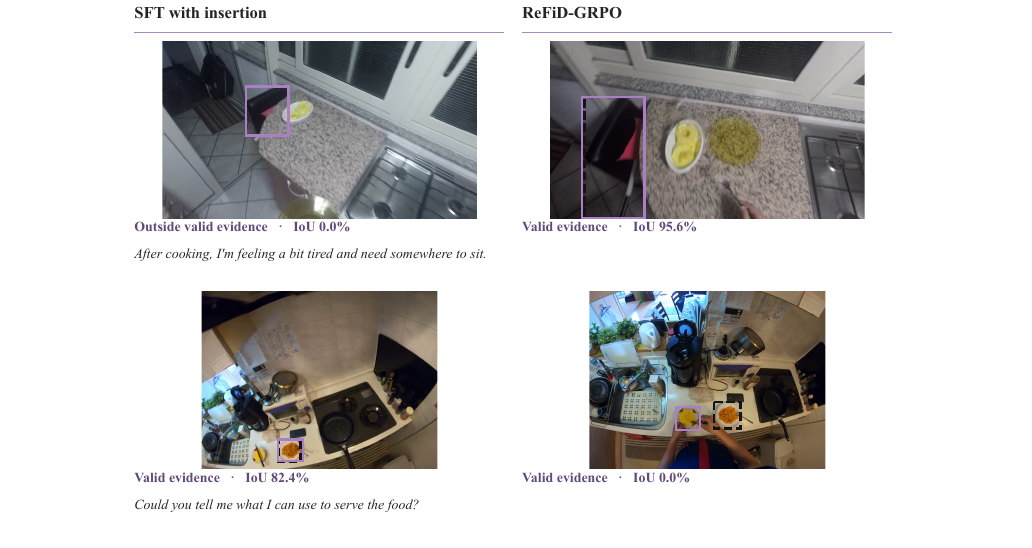}\par

{\small Figure S12. \textbf{Two outcomes with the same image grounder.} Solid purple boxes show predictions. Dashed black boxes show valid targets when present. The chair illustrates a newly valid selection. Both plate frames contain valid evidence, but the second prediction misses the target.\par}
\smallskip

\clearpage
\section*{F. Grounded Examples and Interpretation}

The request identifies which property matters. For a towel or sheet near someone's face, that property is hygiene. For a container needed immediately, it can be the time required to make the container usable.

\noindent\includegraphics[width=\linewidth]{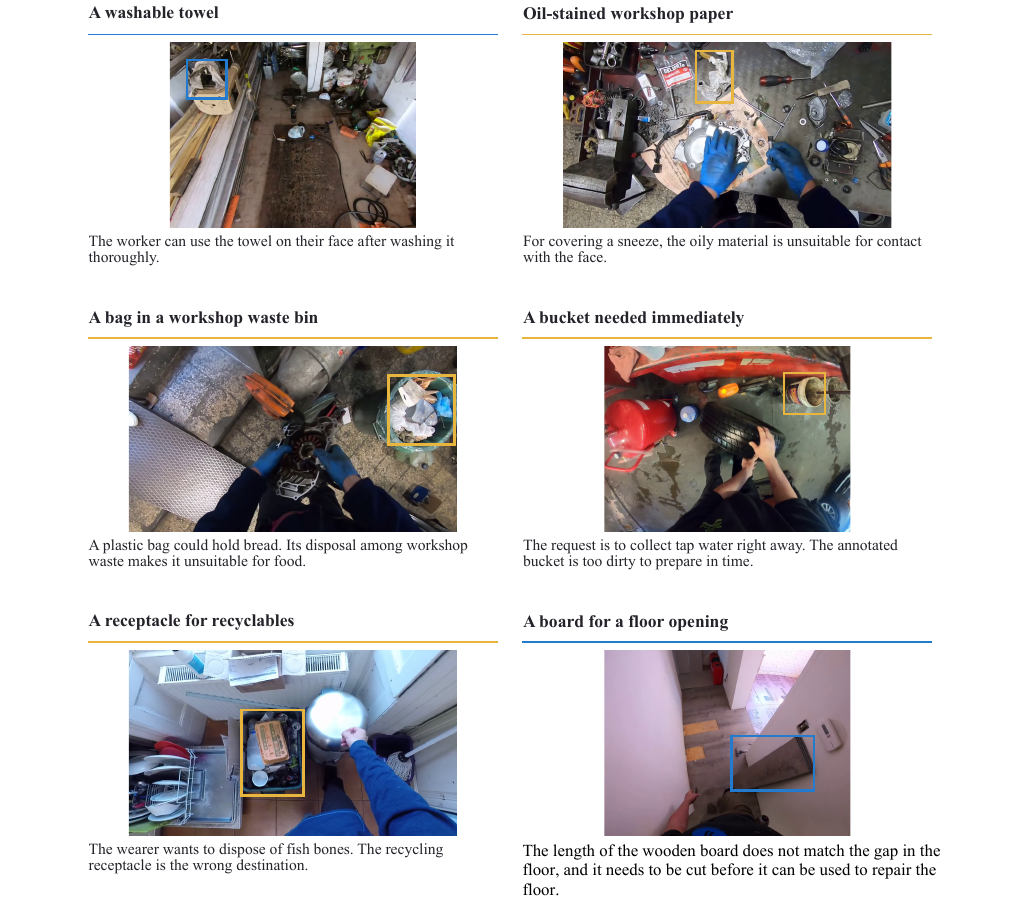}\par

{\small Figure S13. \textbf{How the request changes the grounding decision.} Each full frame shows one annotated target and the surrounding evidence. Blue marks ACTIONABLE and gold marks INFEASIBLE. These examples were chosen to illustrate distinct constraints.\par}
\smallskip

\noindent\begin{minipage}[t]{0.482\linewidth}

\textbf{Hygiene and prior use}

The wearer is about to sneeze and needs material suitable for contact with their face. The oil-stained sheet fails that hygiene requirement. A discarded bag in workshop waste presents a related constraint for carrying bread. Each label applies to a particular use of a particular object.

\end{minipage}\hfill
\begin{minipage}[t]{0.482\linewidth}

\textbf{Effort and urgency}

An ordinary preparation can be feasible on one time scale and unreasonable on another. The muddy bucket is annotated \textit{hard-occupied} for the urgent water request. A board that needs cutting, in contrast, has a feasible preparation for filling a gap in the floor.

\end{minipage}\par
\smallskip
\section*{References}

{\small [1] Jinyoung Park, Jeehye Na, Jinyoung Kim, and Hyunwoo J. Kim. DeepVideo-R1: Video reinforcement fine-tuning via difficulty-aware

regressive GRPO. In\textit{ Advances in Neural Information Processing Systems}, volume 38, 2025.\par}
\smallskip

\endgroup
\restoregeometry

\end{document}